\documentclass{article}
\usepackage{arxiv}
\usepackage[T1]{fontenc}
\usepackage[utf8]{inputenc}
\usepackage{microtype}
\usepackage{amsmath,amssymb}
\usepackage{booktabs,longtable,tabularx,array}
\usepackage{listings}
\usepackage{graphicx}
\usepackage{tikz}
\usetikzlibrary{positioning,arrows.meta}
\usepackage[authoryear,round,sort]{natbib}
\usepackage{xcolor}
\usepackage[colorlinks=true,linkcolor=blue!50!black,citecolor=blue!50!black,urlcolor=blue!50!black]{hyperref}
\newcolumntype{Y}{>{\raggedright\arraybackslash}X}
\newcolumntype{P}[1]{>{\raggedright\arraybackslash}p{#1}}
\title{Build, Buy or Share for Enterprise AI Agents: A Stochastic Framework for Cost, Value, Reuse and Rollout Timing}
\renewcommand{\shorttitle}{Build, Buy or Share for Enterprise AI Agents}
\renewcommand{\headeright}{Preprint}
\renewcommand{\undertitle}{Preprint (version 4)}
\author{Brian Freeman, PhD\\Trane Technologies\\\texttt{brian.freeman@tranetechnologies.com}
\And
Sashi Sivarajan\\Trane Technologies\\\texttt{Sashi.Sivarajan@tranetechnologies.com}}
\date{December 14, 2026}
\begin{document}
\maketitle

\begin{abstract}
We compare 12 independently developed in-house artificial-intelligence (AI) agent services with a commercial platform assumed to provide shared connectors, permission-aware search and agent tooling, and then extend the comparison to portfolio sourcing with a shared internal foundation. Logged large-language-model (LLM) effort decompositions feed a paired six-year simulation of cost, rollout and discounted economic net value (DENV), which is not financial net present value (NPV). Platform delivery still requires about 44\% of in-house person-days. Under the original illustrative assumptions, which include full realisation of saved capacity and count some potentially overlapping benefits, the platform has a mean DENV advantage of \$2.04 million and leads in 74\% of paired draws (a conditional fraction, not a procurement success probability; 5th--95th percentile difference $-\$3.33$ million to $+\$7.14$ million). Deterministic scenarios show that a capacity-value haircut, shared internal infrastructure or platform integration gaps can reverse the ranking. A second stage evaluates 4,097 whole-agent assignments across independent, shared, buy and mixed sourcing, with shared cost and schedule tied to an assumed capability-maturity parameter. In a synthetic experiment at maturity 0.5, the shared build has the highest mean DENV (\$29.30 million, against \$27.53 million for buying), and no mixed assignment is preferred. A deterministic frontier with full benefit realisation places this maturity setting near the shared/buy boundary. All results are conditional on synthetic assumptions. A matched pilot must measure net task outcomes, internal work and recurring costs before the thresholds guide a decision.
\end{abstract}
\keywords{enterprise AI agents \and build versus buy \and portfolio sourcing \and software reuse \and benefit realisation \and decision uncertainty}

\section{Introduction}
Enterprise artificial-intelligence (AI) agents can retrieve documents, call tools and help employees complete tasks across repositories~\citep{lewis2020rag,yao2023react}. Delivering a portfolio requires connectors, permission handling, evaluation and organisational adoption as well as a model application programming interface (API). A subscription can shorten delivery, yet it leaves internal configuration and assurance work. A bespoke service can avoid a seat fee, yet its value arrives only after build and rollout.

The analysis has two stages. The first compares two specific architectures. In the first, an internal team builds each of 12 agents as an independent production service, with no reusable internal search or connector layer; we call this architecture \emph{Independent}, and it is what the in-house services of the archived v2 and v3 analyses denote. In the second, a commercial platform (\emph{Buy}) supplies a common search and agent layer, including assumed connectors for every named non-custom source. The platform still requires local configuration, security review, evaluation and adoption work. The original stochastic comparator has no shared \emph{internal} platform; we examine one such design as a deterministic sensitivity scenario (Section~\ref{sec:analytic}).

The second stage adds a \emph{Shared} internal build, in which a reusable foundation lowers marginal agent cost and delivery time as a function of an assumed capability-maturity parameter, and a \emph{Mixed} architecture that sources some agents commercially and others internally. It evaluates whole-agent assignments only; component-level mixing, scheduling and option value are not simulated. Sections~\ref{sec:calibration}--\ref{sec:frontier} describe the second-stage calibration, evaluation and sourcing frontier. The study is a synthetic decision aid, not a forecast or a general finding that buying, sharing or mixing is preferable.

The contribution is a paired decision model that exposes residual work, rollout delay and delivered economic value; a repeatability audit of the logged large-language-model (LLM) effort estimates; analytic tests of benefit realisation, internal reuse and platform gaps; and a static portfolio-sourcing formulation with testable propositions for later empirical work. Appendix~\ref{app:conventions} defines acronyms, accounting and notation, Appendix~\ref{app:inputs} records inputs and capabilities, Appendix~\ref{app:estimator} documents the estimator, Appendix~\ref{app:derivations} gives derivations, Appendix~\ref{app:results} contains detailed results, Appendix~\ref{app:pilot} gives a pilot template, Appendix~\ref{app:portfolio} records the rescaled portfolio inputs, and Appendix~\ref{app:general} states the general capability-level formulation.

\section{Related work}
Sourcing research places production cost beside control and asset specificity~\citep{williamson1979transaction,lacity1998empirical}. Information-technology (IT) value studies emphasise complementary changes and benefits actually realised, rather than merely available functionality~\citep{melville2004review,ward1996benefits}. This paper offers a decision artefact and synthetic demonstration; design-science methodology makes subsequent field evaluation a separate obligation~\citep{peffers2007designscience}. Experiments on AI assistance show task-specific productivity potential~\citep{noy2023experimental,brynjolfsson2025generative,cui2026effects}; Freeman and colleagues' task-specific assistant study is also relevant to measurement design~\citep{freeman2024taskspecificproductivity}. None of these effect sizes is transferred into our synthetic enterprise-agent inputs. Effort estimates are uncertain~\citep{jorgensen2007systematic}, and repeated LLM estimates are not validated merely by agreement; this motivates both logged passes and an external calibration step. Lifecycle engineering studies describe continuing data and evaluation work~\citep{sculley2015hidden,amershi2019softwareengineering}. Work on consistent procedures for industrial LLM output is relevant to evaluation and checking tasks under either sourcing option~\citep{freeman2026epistemicstability}. Algorithmic-auditing research and contestable metadata governance both motivate evidence review and human intervention under either sourcing choice~\citep{raji2020accountability,akhtar2026contestable}. Software-reuse economics predates agentic AI: Poulin et al.\ account explicitly for reuse investment and maintenance~\citep{poulin1993business}, and Favaro et al.\ connect reuse to strategic flexibility and option valuation~\citep{favaro1998value}. Baldwin links modularity to configurable architectures and options~\citep{baldwin2023design}, and Brynjolfsson and Hitt emphasise complementary organisational investments in IT value~\citep{brynjolfsson2000beyond}. These foundations motivate the constructs in Section~\ref{sec:capability}; they do not establish the novelty of the terminology or validate any numerical input.

\begin{table}[!ht]
\centering\small
\caption{Research used in the decision framework; citations support the stated role, not the synthetic input values.}
\begin{tabularx}{\textwidth}{@{}p{0.27\textwidth}YY@{}}
\toprule Source & Relevant contribution & Gap for this comparison \\
\midrule
Sourcing and IT value~\citep{lacity1998empirical,melville2004review,ward1996benefits} & Cost, governance and benefit realisation require joint attention. & No estimates for this 12-agent architecture. \\
AI task studies~\citep{brynjolfsson2025generative,cui2026effects,freeman2024taskspecificproductivity} & Task outcomes can be measured in actual use. & Gains from an available tool do not price delivery or compare two sourced agents. \\
Estimation and sensitivity~\citep{jorgensen2007systematic,saltelli2010sensitivity} & Calibration and sensitivity affect decision credibility. & Repeated LLM agreement and one-at-a-time ranges cannot establish accuracy or global importance. \\
\bottomrule
\end{tabularx}
\end{table}

\section{Decision setting}
A hypothetical company has 6,000 platform seats and 12 proposed agents across IT, legal, finance, procurement, supply chain, human resources (HR) and customer functions. The sum of use-case user counts is 7,555 because roles overlap. The broad policy assistant has 4,500 target users; other agents serve narrower workflows. Specifications state sources, freshness, access controls, citations and interface requirements. All monetary and adoption ranges are illustrative assumptions; no vendor quote or local field measurement supports them.

\begin{table}[!ht]
\centering\small
\caption{Capabilities assumed in the original comparison. A connector's existence is an assumption, not a verified product claim.}
\begin{tabularx}{\textwidth}{@{}P{0.28\textwidth}YY@{}}
\toprule Capability & Independent in-house services & Commercial platform \\
\midrule
Common software-as-a-service (SaaS) connectors & Built per agent or source. & Available for all named non-custom systems; custom sources need integration. \\
Source access-control list (ACL) propagation & Per-agent synchronisation and tests. & Permission-aware index assumed; local mapping and testing remain. \\
Freshness and host-application integration & Built to each use-case specification. & Configured and verified; non-standard needs may become gaps. \\
Evaluation and governance & Internal rubrics, test sets and review. & Internal rubrics, test sets and review still required; platform tools assist. \\
User interface (UI) and monitoring & Built for each service. & Shared chat and analytics assumed; workflow-specific UI may require work. \\
\bottomrule
\end{tabularx}
\end{table}

\section{Framework}\label{sec:framework}
\subsection{Effort and cost}
For use case $u$, a logged LLM decomposition divides estimated person-days into common work $E_{c,u}$, in-house-only work $E_{1,u}$ and platform-only work $E_{2,u}$. Its residual effort ratio is
\begin{equation}\label{eq:effort}
q_u=\frac{E_{c,u}+E_{2,u}}{E_{c,u}+E_{1,u}}.
\end{equation}
Each option retains common evaluation, security and change-management work. The original simulation anchors modal staffing to the in-house person-days, samples build duration and cloud spend, then applies a portfolio-wide residual multiplier $M\sim\operatorname{Tri}(0.8,1.1,2.0)$ and caps residual platform cost at the in-house engineering base. That cap is a baseline restriction; actual integration can exceed bespoke cost. The platform pays an assumed \$1.62 million annual fee (6,000 seats at \$270), while in-house services incur usage and fixed running costs. Both options accrue maintenance at 20\% of their build or residual cost after rollout. Appendix~\ref{app:inputs} states all ranges.

\subsection{Economic benefits and accounting}
The original annual gross-value estimate adds time saved, duplicate work avoided and reduced incidents. Its time term values recovered hours at a loaded rate. Such hours represent \emph{potential capacity value}; they release cash only when spending is demonstrably avoided. Internal duplicate-work hours can overlap with the time term, and incident reduction must be net of agent-introduced errors. The original results use full realisation, no deduplication and no review-time deduction. We therefore call their result \emph{discounted economic net value} (DENV), not financial net present value (NPV).

For a measured application, let $H_{m,u}^{\rm net}$ be saved task hours after review, correction and user effort under option $m$; $c_{m,u}$ the fraction converted into useful capacity; $D^{\rm ext}_{m,u}$ avoided external spend; $D^{\rm int}_{m,u}$ potentially avoided internal work; $\omega_{m,u}$ its overlap with $H^{\rm net}$; and $A^{\rm net}_{m,u}$ expected avoided incident loss net of new errors. Annual economic value is
\begin{equation}\label{eq:generalvalue}
V_{m,u}^{E}=c_{m,u}r_uH_{m,u}^{\rm net}+D^{\rm ext}_{m,u}+(1-\omega_{m,u})D^{\rm int}_{m,u}+A^{\rm net}_{m,u}.
\end{equation}
Each term can also carry a separately estimated realisation factor when evidence requires it. Financial NPV instead includes only demonstrated cash releases, avoided external payments and expected loss reductions that the decision maker accepts as cash-equivalent; unmonetised capacity belongs in a companion operational score. A worker's summed saved hours across agents must be bounded by their annual hours in the affected work. The v2 platform factor $s\leq1$ is a scenario choice, not a technical ceiling: the two-sided formulation permits $V_2^E/V_1^E>1$.

\subsection{Rollout and paired value}
Let $\ell_W(t)$ be the average live fraction in year $t$ for a uniform rollout over $W$ years, and $\beta_W(t)$ its build-spend share. For $t=0,\ldots,5$, annual economic net value under in-house build and platform is respectively
\begin{align}\label{eq:annual}
N_1(t)&=V_1\ell_n(t)-B\beta_n(t)-(0.2B+R)\ell_n(t),\\
N_2(t)&=V_2\ell_P(t)-B_{\rm res}\beta_P(t)-0.2B_{\rm res}\ell_P(t)-L(1+a)^{\max(0,t-1)}.
\end{align}
The six-year paired DENV advantage is
\begin{equation}\label{eq:advantage}
\Delta_d=\sum_{t=0}^{5}\frac{N_2(t)-N_1(t)}{(1+d)^{t+1}},\qquad d=0.08.
\end{equation}
The baseline samples inputs jointly for each paired draw. Its 90\% interval means the 5th to 95th percentiles of simulated draws; it is not a confidence interval for measured outcomes. Appendix~\ref{app:derivations} derives an undiscounted license threshold and a discounted value-share contour. At equal delivered value and zero escalation, the timing contribution over horizon $T\geq\max(n,P)$ is $V(n-P)/2$.

\subsection{Capability-aware and mixed-portfolio sourcing}\label{sec:capability}
The deterministic sensitivity analysis (Tables~\ref{tab:analytic} and~\ref{tab:robust}) shows that the relative economic advantage can reverse under alternative assumptions about shared infrastructure, rollout timing, benefit realisation and platform capability gaps. The sourcing decision can therefore be framed at the level of shared capabilities and individual use cases, rather than by imposing a uniform architecture on the whole portfolio.

Large enterprises rarely operate in a greenfield environment. They have varying maturity in data platforms, integration services, semantic models, enterprise applications, security and AI infrastructure, and these capabilities can materially change the cost, speed and value of later AI investments. Table~\ref{tab:architectures} names the four architectures used from here on. The in-house services of Sections~\ref{sec:framework}--\ref{sec:analytic} and Appendices~\ref{app:conventions}--\ref{app:pilot} are the \emph{Independent} architecture; the commercial platform is \emph{Buy}.

\begin{table}[!ht]
\centering\small
\caption{Sourcing architectures and the terms used for them in this paper.}
\label{tab:architectures}
\begin{tabularx}{\textwidth}{@{}p{0.16\textwidth}Y@{}}
\toprule Architecture & Description \\
\midrule
Independent & Each agent is developed as an independent production service with no reusable internal layer (the ``in-house'' option of the archived v2 and v3 analyses). \\
Buy & Agents are delivered through a commercial enterprise platform. \\
Shared & Agents build on reusable internal data, integration, governance and AI capabilities. \\
Mixed & Some agents are sourced commercially and the others from the shared internal foundation. The evaluated model assigns whole agents; it does not select components. \\
\bottomrule
\end{tabularx}
\end{table}

An enterprise could acquire commercial search, retrieval and agent-building capabilities while retaining ownership of strategic data assets, semantic models, specialised business logic and critical application integrations. The decision then concerns the combination of capabilities, not a single sourcing strategy for the whole portfolio. In the evaluated model (Section~\ref{sec:assignment}) that combination is an agent-level assignment, not a component-level choice.

The enterprise agentic sourcing and reuse (EASR) lens characterises alternatives with six decision criteria:
\begin{itemize}
\item enterprise capability maturity: which foundational capabilities already exist;
\item platform capability fit: how well the platform satisfies the requirements;
\item strategic differentiation: which capabilities warrant enterprise ownership;
\item reuse potential: how many later use cases could benefit;
\item productionisation friction: which dependencies influence effort and time to realised value; and
\item lifecycle economics: the long-term effect, including maintenance, licensing, integration and switching costs.
\end{itemize}
These criteria are qualitative. In the evaluated model, maturity enters as the parameter $\mu$, platform fit as the use-case scores $\phi_u$, reuse as a maturity-indexed cost reduction, friction as a readiness lag, and lifecycle economics through discounted economic net value. Strategic differentiation and control are not quantified.

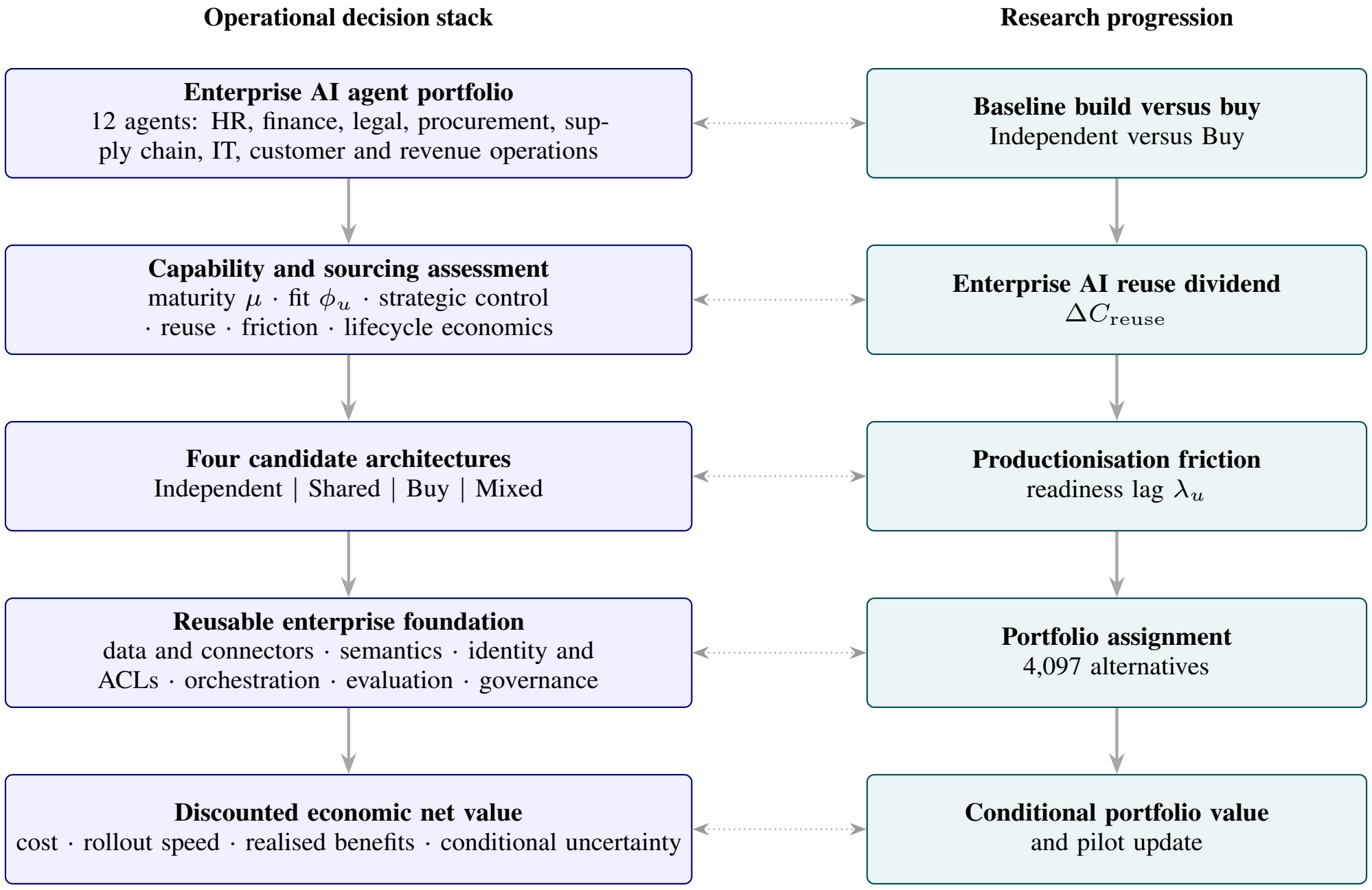
\begin{figure}[!ht]
\centering
\begin{tikzpicture}[
  op/.style={draw=blue!50!black,fill=blue!6,rounded corners=2pt,align=center,font=\scriptsize,text width=6.4cm,minimum height=1.05cm,inner sep=3pt},
  st/.style={draw=teal!60!black,fill=teal!8,rounded corners=2pt,align=center,font=\scriptsize,text width=4.6cm,minimum height=1.05cm,inner sep=3pt},
  down/.style={-{Stealth[length=2mm]},thick,gray!70},
  link/.style={{Stealth[length=1.6mm]}-{Stealth[length=1.6mm]},densely dotted,gray!80}]
  \node[font=\scriptsize\bfseries] at (0,1.0) {Operational decision stack};
  \node[font=\scriptsize\bfseries] at (7.4,1.0) {Research progression};
  \node[op] (o1) at (0,0) {\textbf{Enterprise AI agent portfolio}\\12 agents: HR, finance, legal, procurement, supply chain, IT, customer and revenue operations};
  \node[st] (s1) at (7.4,0) {\textbf{Baseline build versus buy}\\Independent versus Buy};
  \node[op] (o2) at (0,-1.7) {\textbf{Capability and sourcing assessment}\\maturity $\mu$ $\cdot$ fit $\phi_u$ $\cdot$ strategic control $\cdot$ reuse $\cdot$ friction $\cdot$ lifecycle economics};
  \node[st] (s2) at (7.4,-1.7) {\textbf{Enterprise AI reuse dividend}\\$\Delta C_{\rm reuse}$};
  \node[op] (o3) at (0,-3.4) {\textbf{Four candidate architectures}\\Independent $\mid$ Shared $\mid$ Buy $\mid$ Mixed};
  \node[st] (s3) at (7.4,-3.4) {\textbf{Productionisation friction}\\readiness lag $\lambda_u$};
  \node[op] (o4) at (0,-5.1) {\textbf{Reusable enterprise foundation}\\data and connectors $\cdot$ semantics $\cdot$ identity and ACLs $\cdot$ orchestration $\cdot$ evaluation $\cdot$ governance};
  \node[st] (s4) at (7.4,-5.1) {\textbf{Portfolio assignment}\\4,097 alternatives};
  \node[op] (o5) at (0,-6.8) {\textbf{Discounted economic net value}\\cost $\cdot$ rollout speed $\cdot$ realised benefits $\cdot$ conditional uncertainty};
  \node[st] (s5) at (7.4,-6.8) {\textbf{Conditional portfolio value}\\and pilot update};
  \foreach \a/\b in {o1/o2,o2/o3,o3/o4,o4/o5,s1/s2,s2/s3,s3/s4,s4/s5} {\draw[down] (\a.south) -- (\b.north);}
  \foreach \a/\b in {o1/s1,o2/s2,o3/s3,o4/s4,o5/s5} {\draw[link] (\a.east) -- (\b.west);}
\end{tikzpicture}
\caption{Proposed conceptual decision framework, not an empirically validated result. Each tier of the operational decision stack (left) is paired with the research construct it motivates (right).}
\label{fig:stack}
\end{figure}

\subsection{Enterprise AI reuse dividend and break-even conditions}\label{sec:reuse}
The economics of the first enterprise AI agent can differ from those of the tenth or twentieth. Early investments often establish capabilities that extend beyond the immediate use case:
\begin{itemize}
\item enterprise data connectivity and ingestion;
\item semantic models and business context;
\item identity and permission management;
\item API and tool integration;
\item agent orchestration;
\item evaluation and observability;
\item security and governance; and
\item deployment and lifecycle management.
\end{itemize}
Once established, these capabilities can potentially be reused across later agents, reducing marginal development effort and accelerating value realisation. The \emph{enterprise AI reuse dividend} is the discounted lifecycle cost reduction attributable to reusable enterprise capabilities, net of the incremental investment needed to establish, maintain and adapt them. Commercial platforms may also generate reuse dividends, so reuse should be evaluated under both internally developed and commercially acquired architectures. In the experiment of Section~\ref{sec:calibration}, reuse enters only as a static, maturity-indexed cost and schedule factor applied to whole agents. A dynamic relationship in which marginal effort falls with cumulative, order-dependent delivery remains a research proposition (H1 and H4 in Section~\ref{sec:propositions}) and is not modelled.

Let $K_0$ denote the incremental, undiscounted foundation investment, $b_{\rm ind}$ the independent build cost per agent, $b_{\rm sh}$ the marginal shared build cost and $\nu$ the number of comparable agents. Ignoring timing and maintenance, the independent cost is $\nu b_{\rm ind}$ and the shared cost is $K_0+\nu b_{\rm sh}$. The reuse cost dividend and its break-even count are
\begin{equation}\label{eq:reuse}
\Delta C_{\rm reuse}(\nu)=\nu\,(b_{\rm ind}-b_{\rm sh})-K_0,\qquad \nu^*=\Bigl\lceil\frac{K_0}{b_{\rm ind}-b_{\rm sh}}\Bigr\rceil .
\end{equation}
If $b_{\rm ind}>b_{\rm sh}$, the first nonnegative dividend occurs at $\nu^*$; if $b_{\rm ind}\le b_{\rm sh}$ and $K_0>0$, no finite break-even exists. For $K_0=\$0.5$M, $b_{\rm ind}=\$0.25$M and $b_{\rm sh}=\$0.15$M, the dividend is exactly zero at five agents, and twelve agents yield \$0.7M of net construction savings. These are illustrative assumptions, not measured enterprise costs.

\begin{figure}[!ht]
\centering
\begin{tikzpicture}[x=0.40cm,y=0.85cm,font=\small]
  \draw[black] (-1,-0.25) rectangle (21,5.25);
  \foreach \x in {0,5,10,15,20} {
    \draw (\x,-0.25) -- (\x,-0.34) node[below] {\x};
  }
  \foreach \y in {0,1,2,3,4,5} {
    \draw (-1,\y) -- (-1.2,\y) node[left] {\y};
  }
  \node[below] at (10,-0.85) {Agents delivered};
  \node[rotate=90] at (-3.2,2.5) {Cumulative build cost (\$M)};
  \draw[blue!75!black,thick] (0,0) -- (20,5);
  \draw[orange,thick] (0,0.5) -- (20,3.5);
  \fill[blue!75!black] (5,1.25) circle (2pt);
  \draw[blue!75!black,thick] (-0.3,4.9) -- (0.8,4.9);
  \node[anchor=west] at (1.1,4.9) {Independent};
  \draw[orange,thick] (-0.3,4.5) -- (0.8,4.5);
  \node[anchor=west] at (1.1,4.5) {Shared};
\end{tikzpicture}
\caption{Derived undiscounted construction-cost break-even, excluding operations and benefits. Independent cost $0.25\nu$ and shared cost $0.5+0.15\nu$ (\$M) cross at $\nu^*=5$ and \$1.25M; at $\nu=20$ they are \$5.0M and \$3.5M. Values are the illustrative assumptions in the text.}
\label{fig:breakeven}
\end{figure}
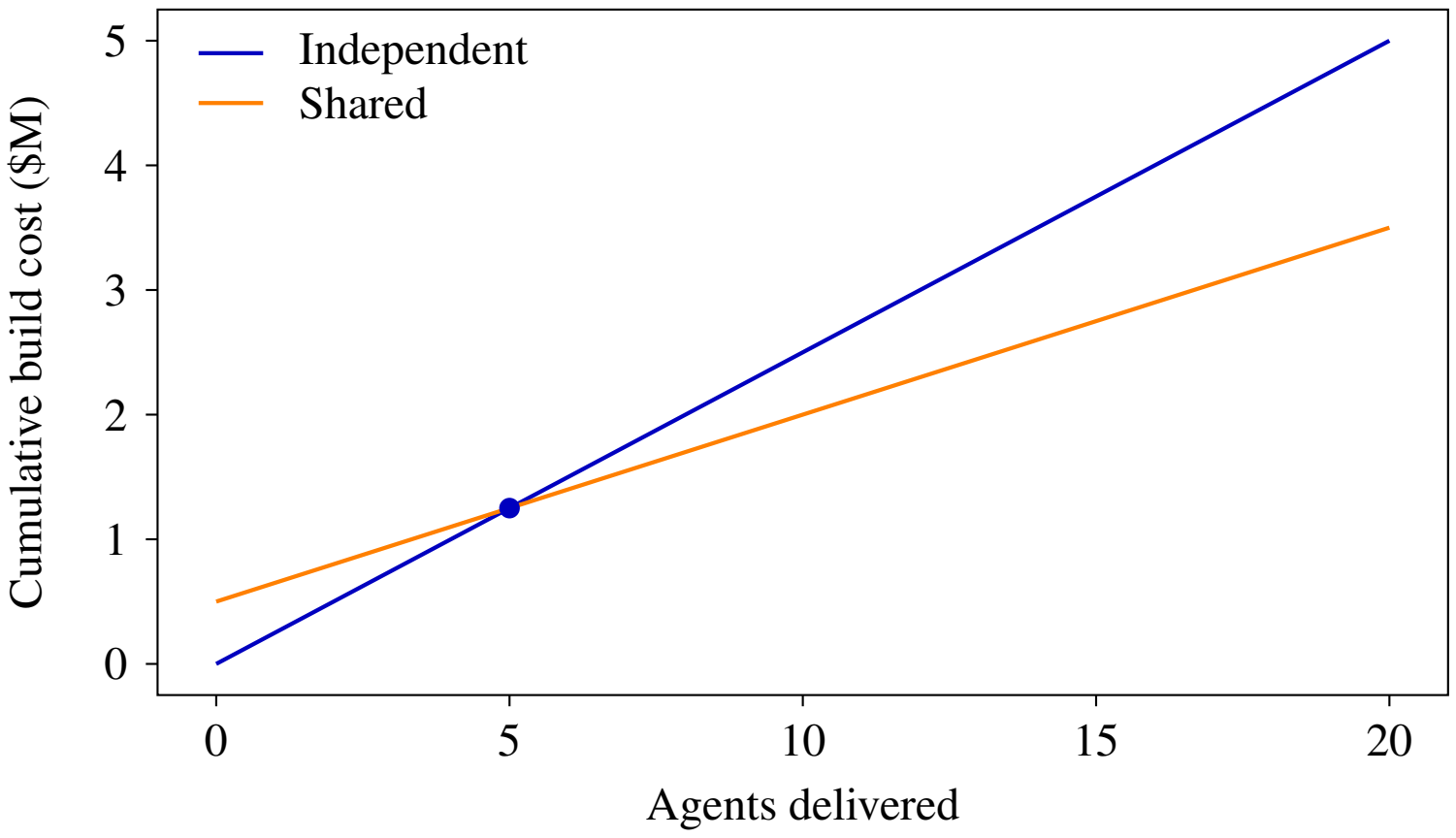

For heterogeneous deployments, let $\tau_u$ be the year of expenditure for agent $u$ and $\varkappa_t$ the incremental foundation maintenance in year $t$. With the end-of-year discounting of Appendix~\ref{app:conventions} and the foundation paid in the first year,
\begin{equation}\label{eq:reusediscounted}
\Delta C_{{\rm reuse},d}=\sum_{u}\frac{b_{{\rm ind},u}-b_{{\rm sh},u}}{(1+d)^{\tau_u+1}}-\frac{K_0}{1+d}-\sum_{t=0}^{T-1}\frac{\varkappa_t}{(1+d)^{t+1}}.
\end{equation}
A positive $\Delta C_{{\rm reuse},d}$ indicates a cost dividend, not necessarily a positive total economic advantage. Earlier benefits and incremental risks belong in DENV separately.

\subsection{Productionisation friction and readiness lag}\label{sec:friction}
Productionisation friction represents the dependencies, additional effort and elapsed time between conceptualisation and sustained delivery of measurable enterprise value. Residual implementation effort, integration, security, evaluation and adoption can be modelled as architecture-specific, time-dependent factors.

\begin{table}[!ht]
\centering\small
\caption{Friction dimensions and the enterprise considerations they cover.}
\label{tab:friction}
\begin{tabularx}{\textwidth}{@{}p{0.18\textwidth}Y@{}}
\toprule Friction dimension & Enterprise consideration \\
\midrule
Data & Accessibility, quality, freshness and ownership. \\
Semantic & Trusted business definitions and domain context. \\
Integration & Enterprise applications, APIs and operational workflows. \\
Governance & Security, privacy, compliance and approval dependencies. \\
Operational & Evaluation, monitoring, reliability and exception management. \\
Adoption & Transition to sustained productive use. \\
Vendor & Platform limitations, dependencies, interoperability and switching constraints. \\
\bottomrule
\end{tabularx}
\end{table}

A commercial platform may accelerate a document-retrieval agent while introducing complexity for specialised engineering data, transactional integration or domain-specific decision logic. Conversely, an internal investment in reusable integration or semantics may initially raise cost but reduce friction across later use cases. Architecture-specific effort, delivery dependencies and value-realisation timelines can represent these effects without counting costs already in the model twice.

Technical deployment, enterprise readiness, operational readiness and economic realisation are distinct milestones. Let $W$ be the construction rollout window and $\lambda\ge0$ the additional lag to productive use. With $G_W(\tau)=\tau^2/(2W)$ for $0\le\tau\le W$ and $G_W(\tau)=\tau-W/2$ for $\tau>W$ (Appendix~\ref{app:derivations}), the annual productive fraction is
\begin{equation}\label{eq:lagged}
\ell_{W,\lambda}(t)=G_W\bigl(\max(t+1-\lambda,0)\bigr)-G_W\bigl(\max(t-\lambda,0)\bigr),
\end{equation}
which reduces to $\ell_W(t)$ when $\lambda=0$. Construction spend follows the uniform rollout convention of Eq.~\eqref{eq:annual}. In the portfolio experiment, maintenance and running costs follow the productive fractions, which delays them and is an optimistic simplification if operations begin earlier.

\subsection{Portfolio assignment and option value}\label{sec:assignment}
The portfolio model evaluated here is a static, whole-agent assignment problem. Let $z_u\in\{0,1\}$ equal 1 if agent $u$ is bought and 0 if it is built on the shared foundation. Let $\Pi^{\rm sh}_u$ and $\Pi^{\rm buy}_u$ be the discounted six-year net contribution of agent $u$ before shared fixed costs under Shared and Buy sourcing, and $\delta_u=\Pi^{\rm buy}_u-\Pi^{\rm sh}_u$. Let $K$ be the discounted present value of the foundation outlay plus foundation maintenance, $J$ the present value of the annual commercial license $L$, and $H_{\rm mix}$ the present value of the mixed coordination cost, each evaluated for a draw $\omega$ of the uncertain inputs. For an assignment $z$, the portfolio DENV in draw $\omega$ is
\begin{equation}\label{eq:portfolio}
\begin{split}
\mathrm{DENV}(z;\omega)={}&\sum_{u=1}^{12}\bigl[\Pi^{\rm sh}_u(\omega)+z_u\delta_u(\omega)\bigr]-K(\omega)\,\mathbf 1\Bigl[\sum_u z_u<12\Bigr]\\
&-J(\omega)\,\mathbf 1\Bigl[\sum_u z_u\ge1\Bigr]-H_{\rm mix}(\omega)\,\mathbf 1\Bigl[0<\sum_u z_u<12\Bigr],
\end{split}
\end{equation}
and the assignment problem is
\begin{equation}\label{eq:portfolioobj}
\max_{z\in\{0,1\}^{12}}\ \mathbb E_\omega\bigl[\mathrm{DENV}(z;\omega)\bigr].
\end{equation}
In the reported experiment the expectation was estimated by the sample mean over 2,000 training draws, and the selected assignment was then evaluated on 5,000 independent draws. The deterministic frontier of Section~\ref{sec:frontier} evaluates $\mathrm{DENV}(z;\omega_0)$ at fixed inputs $\omega_0$, so no expectation is involved there. The vector $z=0$ is Shared, $z=\mathbf 1$ is Buy and the remaining $2^{12}-2=4{,}094$ assignments are Mixed. Independent build is evaluated separately, so the decision maximises expected DENV over $4{,}096$ binary assignments plus the Independent benchmark, that is, $4{,}097$ alternatives. Choices are fixed before evaluation, not selected with hindsight.

The commercial license is paid in full even for a single commercial agent. This deliberately tests an enterprise-wide contract; seat-tier or usage pricing may produce different outcomes and is not tested. Security, access and action safety are feasibility gates in practice; in the numerical experiment all assignments are assumed feasible. Resource contention, explicit scheduling, component-level selection and capability sequencing are outside the evaluated model, so the experiment does not optimise sequencing.

A future opportunity can be valued as a decision tree. If an uncertain opportunity has incremental discounted value $Y_{\rm with}$ after exercising a reusable capability and $Y_{\rm without}$ otherwise, the incremental option value of the foundation is $\mathbb{E}[\max(0,Y_{\rm with})-\max(0,Y_{\rm without})]$ less any incremental reservation cost $K_{\rm res}$, with all values discounted to the same date. This is a decision-tree valuation, not a traded-option price. Opportunities already in the portfolio must be excluded to avoid double counting. No option value is included in the simulation, and no option premium is added to any reported result. The general multi-capability formulation that the evaluated model specialises is stated in Appendix~\ref{app:general} as a research agenda.

\section{Results}
Sections~\ref{sec:original} and~\ref{sec:analytic} use the archived v2 and v3 analyses, in which ``in-house'' denotes the Independent architecture and ``platform'' denotes Buy. Sections~\ref{sec:calibration}--\ref{sec:frontier} report the second-stage portfolio experiment.

\subsection{Original stochastic illustration}\label{sec:original}
The logged decomposition's separately summarised category medians imply 2,046 in-house person-days and a mean residual ratio of 43.9\% across 12 use cases. Eleven use cases satisfy the specified adjacent-pass stability criterion; use case 09 (UC-09) does not within ten passes. These summaries are not one coherent portfolio decomposition, and stability is not accuracy. Appendix~\ref{app:estimator} compares early-stop with all-pass absolute effort.

\begin{table}[!ht]
\centering\small
\caption{Original v2 simulation, $N=100{,}000$ paired draws. Monetary values are economic valuations with full capacity realisation, not cash-flow NPV. All intervals are 5th--95th simulation percentiles.}
\label{tab:baseline}
\begin{tabularx}{\textwidth}{@{}Yrr@{}}
\toprule Six-year quantity & In-house & Platform \\
\midrule
Expected undiscounted cost (\$M) & 7.45 & 13.02 \\
Expected undiscounted gross economic value (\$M) & 58.95 & 65.76 \\
Expected undiscounted economic net value (\$M) & 51.51 & 52.74 \\
Expected DENV at 8\% real (\$M) & 37.24 & 39.28 \\
\midrule
\multicolumn{3}{@{}l}{Paired platform minus in-house DENV: mean $+\$2.04$M; median $+\$2.1$M.} \\
\multicolumn{3}{@{}l}{Paired DENV interval: $-\$3.33$M to $+\$7.14$M; platform ahead in 74\% of draws.} \\
\bottomrule
\end{tabularx}
\end{table}

\begin{figure}[!ht]
\centering
\begin{tikzpicture}[x=0.56cm,y=0.80cm]
  \draw[gray!70] (-6,0) -- (11,0);
  \foreach \x in {-5,0,5,10} {
    \draw[gray!70] (\x,0.08) -- (\x,-0.08);
    \node[below,font=\small] at (\x,-0.10) {\x};
  }
  \draw[densely dashed,black!75] (0,0) -- (0,2.45);
  \node[anchor=east,font=\small] at (-6.25,1.75) {Baseline};
  \node[anchor=east,font=\small] at (-6.25,0.75) {Combined stress};
  \draw[very thick,blue!65!black] (-3.329,1.75) -- (7.140,1.75);
  \draw[very thick,blue!65!black] (-3.329,1.60) -- (-3.329,1.90);
  \draw[very thick,blue!65!black] (7.140,1.60) -- (7.140,1.90);
  \filldraw[blue!65!black] (2.039,1.75) circle (0.09cm);
  \draw[very thick,orange!75!black] (-5.109,0.75) -- (10.410,0.75);
  \draw[very thick,orange!75!black] (-5.109,0.60) -- (-5.109,0.90);
  \draw[very thick,orange!75!black] (10.410,0.60) -- (10.410,0.90);
  \filldraw[orange!75!black] (2.428,0.75) circle (0.09cm);
  \node[below,font=\small] at (2.5,-0.65) {Platform minus in-house DENV (\$M)};
\end{tikzpicture}
\caption{Paired six-year discounted economic net-value (DENV) differences from the saved v2 simulation. Points are means and whiskers are 5th--95th simulation percentiles, conditional on its full-benefit-realisation assumptions. The dashed line is zero. Baseline: mean $+\$2.039$M, interval $-\$3.329$M to $+\$7.140$M; combined stress: mean $+\$2.428$M, interval $-\$5.109$M to $+\$10.410$M.}
\label{fig:paired}
\end{figure}
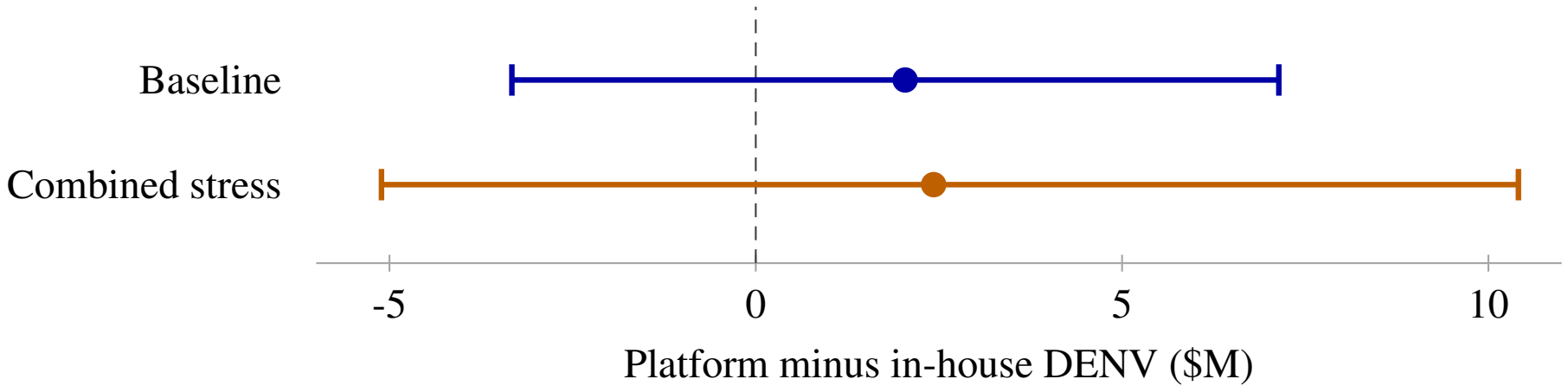

The platform's earlier assumed rollout offsets its higher cost in 74\% of draws under these distributions. This fraction does not estimate how often a real acquisition succeeds. The original combined lognormal-cost-multiplier and cross-use-case rank-correlation stress case has a mean DENV advantage of \$2.43M and a 70\% platform-ahead fraction. The multiplier has median one, permits underruns, and has mean $e^{0.7^2/2}=1.278$; that uplift applies on top of a baseline already above modal cost. The saved stress simulation does not isolate its tail and correlation mechanisms. Appendix~\ref{app:results} separates what can be stated analytically about their means from what requires another simulation.

At fixed platform rollout $P=1$ year, the original \emph{discounted expected-value} contour requires approximately 86\% of bespoke gross economic value, using the baseline valuation and other input distributions. At input means, with no discounting or fee escalation, the break-even annual license is about \$1.82M, and the cumulative advantage crosses zero near 6.6 years if post-deployment conditions persist. These three thresholds use different conventions and are not measured procurement limits. One-at-a-time changes in value share, both rollout windows and license fee produced the largest DENV changes over the ranges tested; this is not a global variance attribution~\citep{saltelli2010sensitivity}.

\subsection{New analytic comparisons}\label{sec:analytic}
The supplementary standard-library calculation inserts saved v2 mean cost and value inputs into Eqs.~\eqref{eq:annual}--\eqref{eq:advantage}. The deterministic calculations in this subsection are \emph{not} new Monte Carlo outputs, probabilities or estimates for a particular firm; the separate portfolio experiment of Sections~\ref{sec:calibration}--\ref{sec:frontier} uses a separate stochastic calibration. The full-realisation mean-input baseline yields $+\$2.046$M, close to the saved stochastic mean because the model's main inputs are largely separable. Appendix~\ref{app:results} gives all scenario assumptions and outputs.

\begin{table}[!ht]
\centering\small
\caption{Analytic mean-input six-year DENV advantage (platform minus in-house, \$M). Each row changes the stated assumption while retaining other mean inputs. No row is a new simulation.}
\label{tab:analytic}
\begin{tabularx}{\textwidth}{@{}Yr@{}}
\toprule Scenario & Advantage \\
\midrule
Original full-realisation valuation & $+2.046$ \\
Half of capacity and internal duplicate value realised & $-0.074$ \\
Same, with 25\% overlap removed from remaining internal duplicate value & $-0.145$ \\
Shared in-house layer: 25\% fixed plus 55\% of remaining build work & $+0.644$ \\
Same internal layer and a 2.5-year in-house rollout & $-2.788$ \\
Platform gap: \$0.5M extra residual work, 1.75-year rollout, 85\% delivered value & $-4.809$ \\
Platform delivers 105\% of bespoke gross value & $+9.246$ \\
\bottomrule
\end{tabularx}
\end{table}

The benefit haircut changes both options' value, yet their live fractions and platform value factor differ, so the haircut does not cancel in the paired advantage. The internal-reuse scenario is an explicit architectural alternative, not a recalibrated v2 draw. The gap scenario adds residual work outside the baseline multiplier formula and tests a combined capability shortfall. The two-sided value row allows platform value above bespoke value. Its numerical magnitude reflects the large assumed gross-value base and should motivate measurement, not extrapolation.

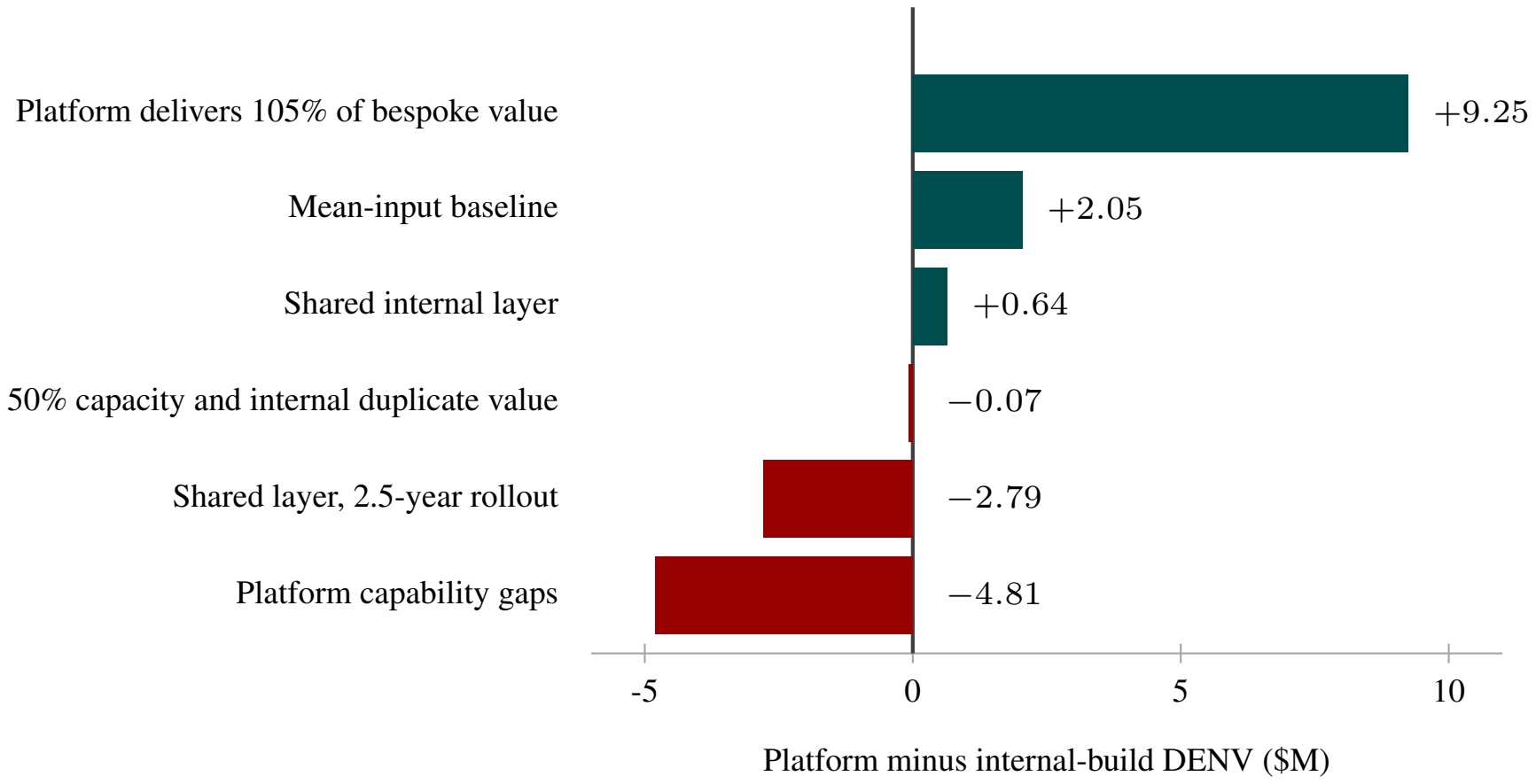
\begin{figure}[!ht]
\centering
\begin{tikzpicture}[x=0.4cm,y=0.72cm]
  \draw[gray!70] (-6,-0.6) -- (11,-0.6);
  \foreach \x in {-5,0,5,10} {
    \draw[gray!70] (\x,-0.5) -- (\x,-0.7);
    \node[below,font=\scriptsize] at (\x,-0.7) {\x};
  }
  \node[below,font=\scriptsize] at (2.5,-1.4) {Platform minus internal-build DENV (\$M)};
  \draw[black!75,thick] (0,-0.6) -- (0,6.1);
  \fill[teal!60!black] (0,5.4) rectangle (9.246,4.6);
  \fill[teal!60!black] (0,4.4) rectangle (2.046,3.6);
  \fill[teal!60!black] (0,3.4) rectangle (0.644,2.6);
  \fill[red!60!black] (-0.074,2.4) rectangle (0,1.6);
  \fill[red!60!black] (-2.788,1.4) rectangle (0,0.6);
  \fill[red!60!black] (-4.809,0.4) rectangle (0,-0.4);
  \node[anchor=west,font=\scriptsize] at (9.4,5.0) {$+9.25$};
  \node[anchor=west,font=\scriptsize] at (2.2,4.0) {$+2.05$};
  \node[anchor=west,font=\scriptsize] at (0.8,3.0) {$+0.64$};
  \node[anchor=west,font=\scriptsize] at (0.3,2.0) {$-0.07$};
  \node[anchor=west,font=\scriptsize] at (0.3,1.0) {$-2.79$};
  \node[anchor=west,font=\scriptsize] at (0.3,0.0) {$-4.81$};
  \node[anchor=east,font=\scriptsize,align=right] at (-6.3,5.0) {Platform delivers 105\% of bespoke value};
  \node[anchor=east,font=\scriptsize,align=right] at (-6.3,4.0) {Mean-input baseline};
  \node[anchor=east,font=\scriptsize,align=right] at (-6.3,3.0) {Shared internal layer};
  \node[anchor=east,font=\scriptsize,align=right] at (-6.3,2.0) {50\% capacity and internal duplicate value};
  \node[anchor=east,font=\scriptsize,align=right] at (-6.3,1.0) {Shared layer, 2.5-year rollout};
  \node[anchor=east,font=\scriptsize,align=right] at (-6.3,0.0) {Platform capability gaps};
\end{tikzpicture}
\caption{Deterministic mean-input scenarios from Table~\ref{tab:analytic}, as platform minus internal-build DENV (\$M, six years, 8\% real). Bars use the saved values $+9.246$, $+2.046$, $+0.644$, $-0.074$, $-2.788$ and $-4.809$ from the v3 supplementary output. The shared-layer rows use a 25\% fixed plus 55\% marginal internal build; the gap row combines \$0.5M extra residual work, a 1.75-year platform rollout and 85\% delivered value. These are not simulations.}
\label{fig:sensitivity}
\end{figure}

Figure~\ref{fig:sensitivity} plots six of the seven rows of Table~\ref{tab:analytic}. It omits the third row (the additional 25\% overlap deduction, $-\$0.145$M) because that bar would sit next to the $-\$0.07$M bar of the 50\% haircut. Its values are those of the other rows of that table; the deterministic mean-input baseline is $+\$2.05$M (Table~\ref{tab:analytic}: $+2.046$). The saved v2 stochastic mean of $+\$2.04$M (Table~\ref{tab:baseline}) is a different quantity.

\subsection{Synthetic portfolio reuse calibration}\label{sec:calibration}
\paragraph{Calibration and validation.} Sections~\ref{sec:calibration}--\ref{sec:frontier} specify a synthetic portfolio experiment using assumed maturity effects, commercial fit scores and shared fixed costs. The formulas below define the calibration; the held-out evaluation and deterministic frontier answer different questions. Boundary locations and sourcing choices depend on these assumptions, and empirical validation requires delivery and outcome measurements. The Declarations record the calculation settings and validation status.

The twelve use cases and their median build, residual and gross-value estimates are taken from Table~\ref{tab:perusecase}. Each column is rescaled proportionally to the Appendix~\ref{app:results} portfolio means (\$2.776M, \$1.591M and \$13.346M respectively), giving the anchors $\bar B_u$, $\bar B_{{\rm res},u}$ and $\bar V_u$ of Table~\ref{tab:portfolio}; the annual internal running cost of \$0.502M is allocated by build-cost share. This is a new synthetic calibration, not a reconstruction of the saved v2 draws. All monetary values are real United States dollar (USD) millions, with a six-year horizon, an 8\% discount rate, maintenance at 20\% of agent construction cost and zero escalation.

At maturity $\mu\in[0,1]$ the shared build cost of agent $u$ is $\bar B_u(1-0.45\mu)$, the shared rollout window is $W_{\rm sh}(\mu)=n(1-0.35\mu)$, the shared readiness lag is $\lambda_{\rm sh}(\mu)=0.25-0.15\mu$ years, and the foundation outlay is $K_0(\mu)=0.5(1-\mu)$ (\$M), paid at the end of the first year, with annual maintenance $\varkappa_t(\mu)=0.10K_0(\mu)$. The Independent lag is $\lambda_{\rm ind}=0.25$ years. The Buy lag is $\lambda_{{\rm buy},u}=0.15+0.5(1-\phi_u)$ years, where $\phi_u$ is the illustrative fit score of Table~\ref{tab:portfolio}. The commercial delivered-value multiplier is
\begin{equation}\label{eq:fitmult}
s_{{\rm buy},u}=\min\bigl\{\max(\phi_0+\phi_u-\bar\phi+\varepsilon_{\rm fit},0),\,1.15\bigr\},\qquad \phi_0=0.92,
\end{equation}
where $\bar\phi=10.91/12\approx0.909$ is the unweighted mean fit and $\varepsilon_{\rm fit}$ is a fit shock. Mixed coordination costs \$0.15M in year one and \$0.05M annually, and the license is $L=\$1.62$M annually. At $\mu=0.5$ these formulas give a shared build multiplier of $0.775$, a shared rollout window of $0.825\,n$ (2.6125 years at $n=3.1667$), a shared lag of $0.175$ years, a foundation outlay of \$0.25M and annual foundation maintenance of \$0.025M. As a hand check, the mean independent build cost is $2.776/12\approx\$0.2313$M per agent, so the per-agent construction saving at $\mu=0.5$ is $0.225\times0.2313\approx\$0.0521$M and the undiscounted construction break-even of Eq.~\eqref{eq:reuse} is $0.25/0.0521\approx4.8$, that is, $\nu^*=5$ agents. These build multipliers are not interchangeable across sections. The shared-layer scenario of Section~\ref{sec:analytic} scales total build cost to $0.25+0.55\times0.75=0.6625$ of the independent cost with no separate foundation outlay, which equals $1-0.45\mu$ only at $\mu=0.75$; the example of Section~\ref{sec:reuse} uses an illustrative marginal ratio of $0.15/0.25=0.6$ with a separate \$0.5M foundation. The three calibrations are illustrative and are not intended to coincide.

Table~\ref{tab:ledger} compares the assumptions of the archived baseline of Section~\ref{sec:original} with those of the reported experiment. The two are separate synthetic calibrations, not a rerun, so the baseline DENV levels of Table~\ref{tab:baseline} (\$37.24M Independent and \$39.28M Buy) and of Table~\ref{tab:portfoliodenv} (\$26.01M and \$27.53M) are not comparable levels. This paper does not apportion the difference between them: isolating the individual contributions requires controlled recalculation, and the ledger gives only the direction of each change.

\begin{table}[!ht]
\centering\small
\caption{Assumption ledger: archived baseline (Section~\ref{sec:original}) versus the reported portfolio experiment (Section~\ref{sec:portfolioresults}). Directions are qualitative; no numerical decomposition of the DENV difference is claimed.}
\label{tab:ledger}
\begin{tabularx}{\textwidth}{@{}p{0.20\textwidth}YY@{}}
\toprule Assumption & Archived baseline (v2, $N=100{,}000$, seed 20261130) & Reported portfolio experiment (seed 20261213) \\
\midrule
Calibration base & Per-use-case triangular input ranges (Appendix~\ref{app:inputs}). & Table~\ref{tab:perusecase} medians rescaled to the Appendix~\ref{app:results} means. \\
Benefit realisation & Full realisation. & Common multiplier $\zeta_{\rm real}\sim\operatorname{Tri}(0.5,0.85,1)$, mean $0.7833$, lowers all gross benefits. \\
Readiness lag & None; value starts at go-live. & Lag $\lambda_u$ after build; delays value. \\
Running and maintenance timing & Follow the live fraction from go-live. & Follow productive fractions; delays costs, an optimistic convention. \\
Commercial value & $s\sim\operatorname{Tri}(0.80,0.95,1.00)$ of bespoke value. & Fit-based multiplier of Eq.~\eqref{eq:fitmult}, clipped to $[0,1.15]$. \\
Shared foundation and license & Fixed license; no shared foundation. & Common multiplier $\zeta_{\rm sh}\sim\operatorname{Tri}(0.75,1,1.25)$ on shared foundation and license. \\
Dependence across agents & Independent use-case draws apart from portfolio-wide $M$, $s$, $n$, $P$. & Common portfolio-wide shocks; these widen dispersion and do not by themselves shift marginal means. \\
Alternatives & Independent and Buy. & Independent plus 4,096 Shared/Buy/Mixed assignments. \\
\bottomrule
\end{tabularx}
\end{table}

The twelve-row calibration is in Table~\ref{tab:portfolio} (Appendix~\ref{app:portfolio}). Its fit scores are scenario parameters, not vendor assessments.

\subsection{Stochastic portfolio results}\label{sec:portfolioresults}
The reported experiment applies common, portfolio-wide independent triangular draws (low, mode, high): a gross value multiplier $\zeta_{\rm val}\sim\operatorname{Tri}(0.5,1,1.5)$; a construction and internal running cost multiplier $\zeta_{\rm cost}\sim\operatorname{Tri}(0.75,1,1.25)$; a gross benefit realisation multiplier $\zeta_{\rm real}\sim\operatorname{Tri}(0.5,0.85,1)$; internal rollout $\operatorname{Tri}(2.5,3,4)$ years; commercial rollout $\operatorname{Tri}(0.75,1,2)$ years; a commercial fit shock $\varepsilon_{\rm fit}\sim\operatorname{Tri}(-0.08,0,0.08)$; and a shared foundation and license multiplier $\zeta_{\rm sh}\sim\operatorname{Tri}(0.75,1,1.25)$. The common shocks induce cross-agent dependence. Realisation scales all gross benefits here, a conservative simplification, unlike the component-specific accounting of Eq.~\eqref{eq:generalvalue}.

As reported, the generator was NumPy's \texttt{default\_rng} with seed 20261213. Two thousand training draws selected the assignment with the maximum sample-mean DENV, followed by 5,000 independent evaluation draws from the same generator. Percentiles are simulation outcomes, not confidence intervals or procurement probabilities.

\begin{table}[!ht]
\centering\small
\caption{Reported six-year DENV (\$M) over the 5,000 evaluation draws at $\mu=0.5$. Percentiles are the 5th and 95th simulation percentiles.}
\label{tab:portfoliodenv}
\begin{tabular}{@{}lrrr@{}}
\toprule Architecture & Mean DENV & 5th percentile & 95th percentile \\
\midrule
Independent & 26.01 & 13.86 & 39.65 \\
Buy & 27.53 & 13.15 & 44.00 \\
Shared & 29.30 & 16.02 & 44.13 \\
Selected portfolio & 29.30 & 16.02 & 44.13 \\
\bottomrule
\end{tabular}
\end{table}

The selected portfolio assigns commercial sourcing to no agent, so it coincides with Shared; the selection step adds no further information here. The reported mean paired advantage over all-Buy is \$1.77M, which equals the difference of the reported means ($29.30-27.53$); this checks the subtraction only. The reported draw-wise lead over all-Buy is 78.9\% of evaluation draws. A uniform architecture is a valid outcome; mixed sourcing is not assumed superior, and this result does not confirm proposition H3 (Section~\ref{sec:propositions}). The comparison with the 74\% platform-ahead fraction of Section~\ref{sec:original} is not like for like, because the comparator and calibration differ (Table~\ref{tab:ledger}).

\begin{figure}[!ht]
\centering
\includegraphics[width=0.62\textwidth]{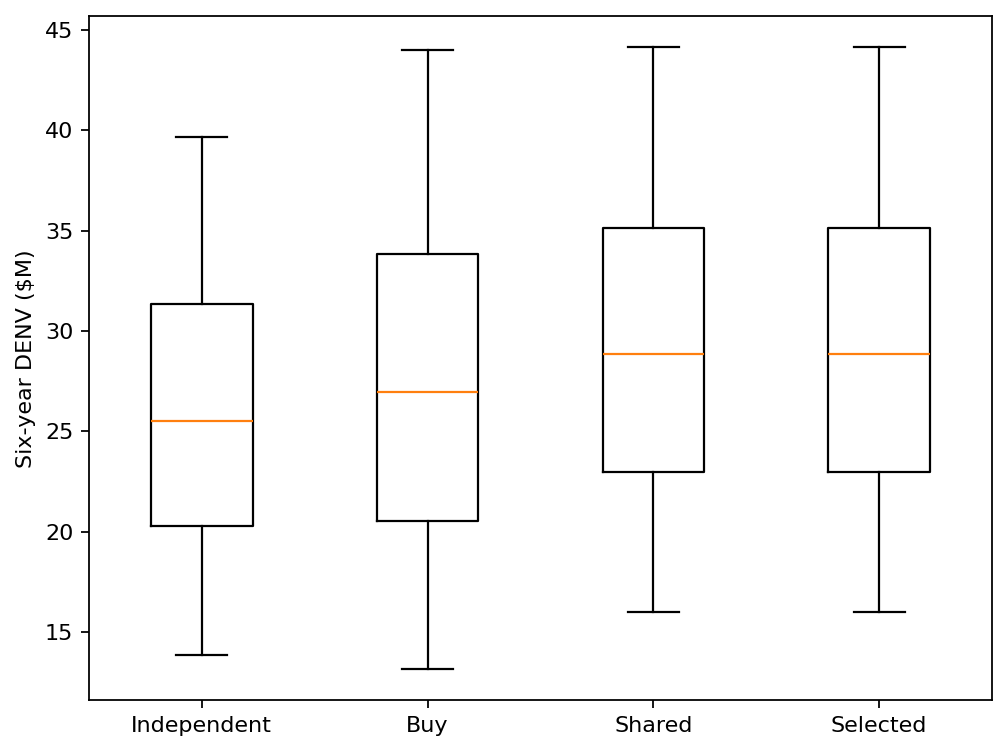}
\caption{Reported held-out synthetic DENV distributions (5,000 evaluation draws, seed 20261213). Whiskers mark the 5th and 95th percentiles, matching Table~\ref{tab:portfoliodenv}; boxes show the interquartile range and the orange line marks the median. Selected equals Shared because the training step selected the all-Shared assignment.}
\label{fig:portfolio}
\end{figure}

\subsection{Deterministic sourcing frontier}\label{sec:frontier}
\begin{figure}[!ht]
\centering
\includegraphics[width=0.66\textwidth]{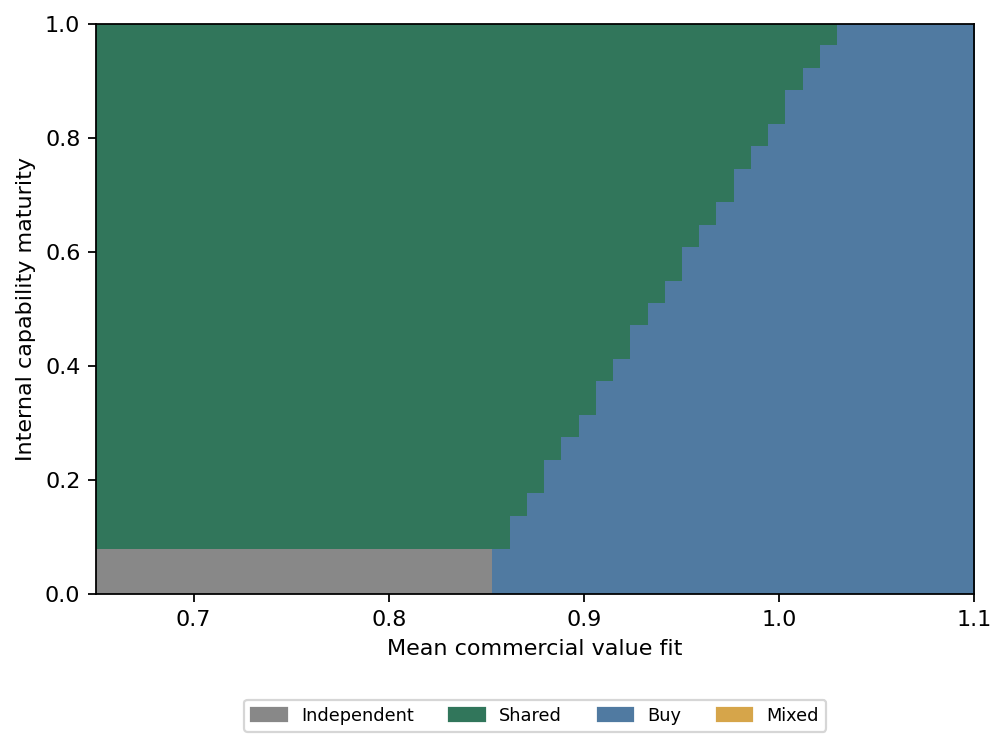}
\caption{Reported deterministic sourcing frontier over a $51\times51$ grid, maximising six-year DENV over all 4,097 alternatives in each cell; no probabilities are implied. The horizontal axis, labelled ``Mean commercial value fit'' in the image, is the central commercial value parameter $\phi_0$ of Eq.~\eqref{eq:fitmult} (0.92 at baseline); values above 1.00 exceed the fit scores of Table~\ref{tab:portfolio} and represent commercial delivered value above bespoke value, within the clip at 1.15. The vertical axis is capability maturity $\mu$, which jointly varies shared build cost, rollout window, readiness lag and foundation cost. The gold Mixed category in the legend has no active cell on this slice.}
\label{fig:frontier}
\end{figure}

The frontier holds the other inputs at deterministic settings: full benefit realisation, unit cost and value multipliers, internal rollout 3.167 years, commercial rollout 1.25 years and zero fit shock. The horizontal axis varies the central commercial value parameter $\phi_0$; the vertical axis varies internal reuse savings, rollout acceleration and foundation cost together. The frontier therefore describes a joint scenario, not the causal effect of maturity alone, and boundary locations depend on the assumed full license, coordination cost and fit heterogeneity. Within this deterministic scenario, the point $\mu=0.5$, $\phi_0=0.92$ lies in the Shared region close to the Shared/Buy boundary, which crosses $\mu=0.5$ near $\phi_0\approx0.93$--$0.94$ in the image. Because the frontier assumes full benefit realisation, unit multipliers and zero fit shock, this proximity does not locate where the ranking of the stochastic experiment of Section~\ref{sec:portfolioresults} would reverse; that threshold was not reported. The frontier shows only that, in the deterministic scenario, a small change in commercial value at this maturity changes the preferred architecture. It does not establish a general advantage of Shared or Mixed sourcing.

Three distinct statements apply to the empty Mixed region. First, \emph{observed raster}: no Mixed cell appears on the evaluated $51\times51$ slice. Second, \emph{analytic hurdle}: for a nonempty proper commercial subset $\mathcal B$, Mixed beats all-Shared only if $\sum_{u\in\mathcal B}\delta_u>J+H_{\rm mix}$, beats all-Buy only if $-\sum_{u\notin\mathcal B}\delta_u>K+H_{\rm mix}$, and must also beat Independent. For orientation, $J\approx1.62\times4.623\approx\$7.49$M at six years and 8\%, whereas the per-agent differences $\delta_u$ implied by the fit spread of Table~\ref{tab:portfolio} are of order \$0.5M in present value; this is order-of-magnitude commentary for this calibration, not an exclusion proof. Third, \emph{no necessity claim}: a full license makes mixing a high hurdle here, but it does not prove that seat-tiered pricing is required for Mixed to emerge. A mixed assignment could be attractive where the incremental contributions of selected commercial agents cover the full license and coordination cost while the retained internal agents cover the shared foundation; the reported slice shows no such case.

\section{Discussion}
\subsection{Accounting, measurement and scope limits}
The result is sensitive to the accounting of employee time. Before treating recovered hours as cash, an owner must identify avoided spend or additional output. Matched tasks can instead establish net minutes, output quality and sustained adoption, then translate them into option-specific realised value. External duplicate payments and incident loss need separate baselines, with agent errors deducted. A use-case-level overlap ledger avoids charging one saved hour to two benefits.

An enterprise decision also needs actual connector and permission tests. A platform connector may exist yet fail a freshness, ACL or host-application requirement. Conversely, shared internal infrastructure can spread fixed work across agents. A two- or three-agent pilot can estimate marginal delivery effort, but cannot alone validate an enterprise rollout window: shared infrastructure, security queues and sequence effects need explicit extrapolation. Appendix~\ref{app:pilot} gives the measurement and update protocol. Evaluation, human intervention and retained evidence are requirements under either sourcing choice~\citep{akhtar2026contestable,nist2023airmf}.

The original simulation assumes independent use-case inputs, uniform rollout, immediate full value at go-live, one estimator and no measured calibration. The combined stress relaxes some cost and dependence assumptions, but it leaves benefits and capability coverage uncertain. The analytic cases of Section~\ref{sec:analytic} change selected assumptions at their means; they do not describe joint uncertainty, tail risk or a mixed-portfolio optimum. The reported portfolio experiment of Sections~\ref{sec:calibration}--\ref{sec:frontier} adds common portfolio-wide shocks and an exhaustive search over 4,097 whole-agent alternatives. It still excludes component-level mixing, scheduling and resource contention, capability sequencing, cumulative learning effects, option value, seat-tier or usage pricing, and correlated risks beyond the common shocks. A future empirical comparison should fit distributions to delivery records and run joint sensitivity on measured benefits, schedules and integration gaps.

\subsection{Testable propositions}\label{sec:propositions}
Table~\ref{tab:hypotheses} states research propositions that the constructs of Section~\ref{sec:framework} suggest. They are propositions for later empirical work, not results of this paper.

\begin{table}[!ht]
\centering\small
\caption{Testable research propositions.}
\label{tab:hypotheses}
\begin{tabularx}{\textwidth}{@{}p{0.30\textwidth}Y@{}}
\toprule Hypothesis & Research proposition \\
\midrule
H1: Reuse dividend & Reusable capabilities reduce marginal delivery effort, controlling for complexity. \\
H2: Maturity-driven sourcing reversal & Increasing internal capability maturity can change the preferred sourcing architecture. \\
H3: Mixed-portfolio advantage & Selective sourcing can outperform uniform strategies after additional coordination costs. The reported experiment selects an all-Shared assignment and therefore does not confirm H3. \\
H4: Capability sequencing & Early foundational investment can increase long-term value despite initial delays. \\
H5: Productionisation friction & Architecture-specific dependencies influence realised value beyond direct development and licensing costs. \\
\bottomrule
\end{tabularx}
\end{table}

\subsection{Industrial enterprise applications}\label{sec:industrial}
The existing portfolio of 12 use cases provides a foundation. An Engineering Digital Thread Agent could connect product lifecycle management (PLM), engineering specifications, manufacturing information, quality records and service history. Unlike conventional knowledge-retrieval agents, it may require complex structured and unstructured data relationships, specialised engineering semantics, legacy application connectivity and controlled operational interactions. It would test whether sourcing economics change as domain complexity, integration requirements and strategic differentiation increase, broadening applicability to industrial enterprises.

Table~\ref{tab:candidates} lists candidate approaches for eight of the twelve use cases. The draft from which this table is taken assigns no candidate to UC-02, UC-04, UC-06 and UC-10. The candidates are hypotheses motivated mainly by the assumed fit scores of Table~\ref{tab:portfolio} (high fit suggesting Buy, intermediate fit suggesting a component hybrid), so they are partly circular with those scenario parameters. They also differ from the reported outcome of Section~\ref{sec:portfolioresults}, where no agent is bought at $\mu=0.5$; the reported experiment does not support them, and actual capability and cost evidence must determine the result. A component hybrid combines commercial and internal components within one agent; the evaluated model of Section~\ref{sec:assignment} assigns whole agents only, so these candidates require the component-level extension stated in Appendix~\ref{app:general}.

\begin{table}[!ht]
\centering\small
\caption{Candidate approaches to test, by use-case identifier (ID). These are candidate hypotheses, not sourcing recommendations. A component hybrid sources components of one agent from both commercial and internal capabilities and lies outside the evaluated whole-agent model.}
\label{tab:candidates}
\begin{tabularx}{\textwidth}{@{}p{0.08\textwidth}Yl@{}}
\toprule ID & Use case & Candidate approach \\
\midrule
UC-09 & Enterprise Policy \& Total Rewards Concierge & Buy \\
UC-01 & IT Incident Triage \& Runbook Resolver & Component hybrid \\
UC-03 & Commercial Contract Clause \& Redline Reviewer & Buy or component hybrid \\
UC-05 & Financial Close \& Variance Commentary Agent & Component hybrid \\
UC-07 & Supplier Risk \& Disruption Response Coordinator & Component hybrid \\
UC-08 & Sales and Operations Planning (S\&OP) Scenario \& Inventory Allocation Assistant & Shared or component hybrid \\
UC-11 & Tier-2 Customer Escalation \& Root-Cause Agent & Component hybrid \\
UC-12 & Enterprise Request-for-Proposal (RFP) \& Security Questionnaire Assembler & Buy \\
\bottomrule
\end{tabularx}
\end{table}

\subsection{Implications and validation}\label{sec:agenda}
Three constructs connect individual agent economics to portfolio economics: the enterprise AI reuse dividend, productionisation friction and portfolio assignment. Sourcing decisions should account for the capabilities accumulated through deployment, the friction removed and the later investments those capabilities enable. The portfolio experiment of Sections~\ref{sec:calibration}--\ref{sec:frontier} evaluates a restricted formulation with synthetic inputs; it illustrates conditional outcomes and does not establish empirical superiority. Further work should establish the conditions under which each architecture becomes preferable.

Validation should vary foundational maturity, reuse, mixed portfolios, investment sequence, productionisation dependencies and specialised industrial use cases against the stochastic baseline. Where delivery evidence is available and approved for research use, implementation effort, reuse rates, integration dependencies, adoption and realised outcomes can calibrate the model. The matched pilot of Appendix~\ref{app:pilot} can add capability identifiers, reuse counts, adaptation hours, foundation maintenance, readiness milestone dates and licensing tiers while keeping its task-level quality, permission and benefit accounting. Successive deployments should be compared while controlling for complexity, with failed reuse attempts and security exceptions recorded, out-of-sample portfolios tested and component-specific benefit realisation estimated. For industrial use cases, PLM and manufacturing data lineage, engineering semantics and controlled write actions should be evaluated before feasibility is assigned. The evaluated model of Section~\ref{sec:assignment} specialises a more general capability-level problem, including component-level sourcing within an agent, which is stated in Appendix~\ref{app:general} but not solved. The software-reuse and modularity literature cited in Section~\ref{sec:capability} motivates these constructs~\citep{poulin1993business,favaro1998value,baldwin2023design,brynjolfsson2000beyond}; it does not establish the novelty of the terminology or validate the numerical inputs.

\section{Conclusion}
In the archived binary comparison, under the stated synthetic baseline, a commercial platform has a modest six-year advantage in discounted \emph{economic} net value over independent in-house services, despite higher total cost. This result depends on broad platform capabilities, faster rollout and full realisation of illustrative benefits. New analytic cases show that plausible benefit accounting, shared in-house infrastructure or platform gaps can reverse the ranking.

The second stage adds a Shared internal build and a Mixed architecture and evaluates whole-agent assignments. In the reported experiment, at maturity 0.5 and under its own calibration, the Shared build has the highest mean DENV and no agent is bought, but in the deterministic frontier, which assumes full benefit realisation, the same maturity setting lies near the Shared/Buy boundary, and the result rests on assumed maturity effects, fit scores and an enterprise-wide license. This second-stage result supersedes no first-stage result: the two use different synthetic calibrations. It neither confirms the Mixed-portfolio proposition nor shows that any sourcing architecture is empirically superior.

The framework supplies a way to update the choice: measure net task outcomes, benefit realisation, connector and ACL performance, internal effort, rollout and recurring price in a matched pilot, then recompute paired differences with uncertainty. Financial NPV should be reported separately when cash consequences are demonstrated.

\section*{Declarations}
\textbf{Funding and competing interests.} Prepared for Trane Technologies. No platform or software vendor funded, participated in or reviewed the work. The generic platform's license price is an assumption, not a quote.

\textbf{Data and code availability.} The synthetic use-case specifications, prompt, ten logged decomposition passes, v2 simulation script and saved output, and the v3 standard-library scenario script and output accompany the manuscript. The v3 scenarios are reproducible without rerunning the v2 simulation. The provenance of the numerical results falls into three tiers:
\begin{enumerate}
\item \emph{Archived and re-runnable:} the v2 paired Monte Carlo (\texttt{run\_synthetic\_simulation\_v2.py}, $N=100{,}000$, seed 20261130, with its saved output) and the v3 deterministic scenarios (\texttt{supplementary\_calculations\_v3.py} and \texttt{supplementary\_results\_v3.json}).
\item \emph{Checked by hand arithmetic for this version:} the rescaling and column sums of Table~\ref{tab:portfolio}, the break-even example of Eq.~\eqref{eq:reuse} and Figure~\ref{fig:breakeven}, and the scalar formulas of Section~\ref{sec:calibration} at $\mu=0.5$. These checks used no code.
\item \emph{Portfolio experiment:} the DENV table of Section~\ref{sec:portfolioresults}, its 78.9\% evaluation-draw lead fraction, Figure~\ref{fig:portfolio}, and the frontier of Section~\ref{sec:frontier} with Figure~\ref{fig:frontier}. Calculation settings are NumPy \texttt{default\_rng}, seed 20261213, 2,000 training and 5,000 evaluation draws, and a $51\times51$ frontier over 4,097 alternatives. The code is not archived with this manuscript. Independent reproduction of this experiment remains a validation step.
\end{enumerate}
No new simulation or script was written for version 4.

\textbf{Use of AI tools.} Claude Opus 5.5 was used for the original LLM task decomposition. AI assistance was used in manuscript revision, including the integration of the portfolio-sourcing material into this version; the authors remain responsible for the content. The decomposition logs do not independently verify the model identifier, session isolation, run dates or default settings. AI assistance also supported the portfolio-sourcing analysis of Sections~\ref{sec:calibration}--\ref{sec:frontier}. No new inference was used for the v3 calculations. The integration of version 4 used AI assistance for drafting but ran no new inference or simulation; the portfolio calculation predates that integration.

\appendix

\section{Acronyms, notation and accounting conventions}\label{app:conventions}
The analysis uses real United States (US) dollars, no general inflation, and end-of-year discount factors $(1+d)^{-(t+1)}$. Year $t=0$ denotes the interval $[0,1)$. A six-year total is the sum over $t=0,\ldots,5$. A ``90\% interval'' in the saved simulation is the empirical 5th--95th percentile range of simulated values under assumed distributions; it is neither a measurement interval nor a confidence interval for enterprise performance. Mean-input scenarios substitute means into the annual equations and have no sampling distribution.

\begin{longtable}{@{}p{0.22\textwidth}p{0.70\textwidth}@{}}
\caption{Acronyms, notation and units.}\label{tab:notation}\\
\toprule Acronym / Symbol & Meaning \\
\midrule\endfirsthead
\toprule Acronym / Symbol & Meaning \\
\midrule\endhead
\multicolumn{2}{@{}l}{\emph{Acronyms and abbreviations.}} \\
ACL & Access-control list. \\
AI & Artificial intelligence. \\
API & Application programming interface. \\
ATS & Applicant-tracking system. \\
CI/CD & Continuous integration and continuous delivery. \\
CLM & Contract lifecycle management. \\
CMDB & Configuration management database. \\
CRM & Customer relationship management. \\
DENV & Discounted economic net value. \\
EASR & Enterprise agentic sourcing and reuse. \\
EO & Effort-overlap (residual internal effort) ratio, Eq.~\eqref{eq:overlapratios}. \\
ERP & Enterprise resource planning. \\
FP\&A & Financial planning and analysis. \\
FTE & Full-time equivalent. \\
GRC & Governance, risk and compliance. \\
HR & Human resources. \\
IaC & Infrastructure as code. \\
ID & Identifier. \\
InfoSec & Information security. \\
IT & Information technology. \\
JSON & JavaScript Object Notation. \\
L/M/H & Low, mode and high triangular distribution parameters. \\
LLM & Large language model. \\
NPV & Net present value. \\
P1--P3 & Priority-1 to priority-3 incident severity levels. \\
PDF & Portable document format. \\
PII & Personally identifiable information. \\
PLM & Product lifecycle management. \\
PO & Purchase order. \\
PR & Pull request. \\
RCA & Root-cause analysis. \\
RFP & Request for proposal. \\
S\&OP & Sales and operations planning. \\
SaaS & Software as a service. \\
SecOps & Security operations. \\
SLA & Service-level agreement. \\
SME & Subject-matter expert. \\
TO & Task-overlap (shared-task) ratio, Eq.~\eqref{eq:overlapratios}. \\
TR & Task-count residual ratio, Eq.~\eqref{eq:overlapratios}. \\
UAT & User acceptance testing. \\
UC & Use case (\texttt{UC-01}--\texttt{UC-12}). \\
UI & User interface. \\
US, USD & United States; United States dollar. \\
UTC & Coordinated Universal Time. \\
UTF-8 & 8-bit Unicode Transformation Format. \\
\midrule
\multicolumn{2}{@{}l}{\emph{Symbols introduced in the archived v2 and v3 baseline.}} \\
$u,m,t,T$ & Use case, sourcing option, year index and six-year horizon. \\
$E_{c,u},E_{1,u},E_{2,u}$ & Common, independent-in-house-only and platform-only estimated person-days. \\
$q_u$ & Residual internal person-day ratio, Eq.~\eqref{eq:effort}. \\
$TO_u,TR_u$ & Shared-task overlap and platform/in-house task-count residual ratio, defined in Appendix~\ref{app:estimator}. \\
$f_u,F_u,D_u,C_u$ & Modal and sampled full-time equivalents (FTEs), sampled build months and sampled monthly cloud/LLM build spend. \\
$U_u,A_u,R_u$ & Target users, sampled active-adoption fraction and annual in-house running cost. \\
$B,B_{\rm res}$ & Portfolio in-house build cost and platform residual internal delivery cost (dollars). \\
$R,L,mf,a$ & Annual in-house running cost, annual platform license, maintenance fraction $0.20$, and annual fee escalation after Year 2. \\
$n,P$ & In-house and platform rollout windows in years. \\
$\ell_W(t),\beta_W(t)$ & Average live fraction and build-spend share in year $t$ for rollout $W$. \\
$V_1,V_2$ & Annual economic value at full deployment for each option. The v2 simplification is $V_2=sV_1$. \\
$s$ & Platform delivered-value factor in v2, restricted to $[0.8,1]$ by assumption only. \\
$c_{m,u},\omega_{m,u}$ & Realised capacity fraction and overlap fraction for internal duplicate-work value. \\
$d,\Delta_d$ & Real discount rate and paired platform-minus-in-house discounted economic net-value advantage. \\
$L^*,s_d^*(P)$ & Undiscounted mean-input license threshold and discounted expected-value share contour, with different conventions. \\
\midrule
\multicolumn{2}{@{}l}{\emph{Symbols introduced in version 4 (Sections~\ref{sec:capability}--\ref{sec:assignment} and~\ref{sec:calibration}--\ref{sec:frontier}).}} \\
$\mu$ & Internal capability maturity, $\mu\in[0,1]$; baseline operating point $\mu=0.5$. (The index $m$ remains the sourcing option.) \\
$\nu,\nu^*$ & Number of comparable agents and the break-even count, Eq.~\eqref{eq:reuse}. \\
$K_0,K,\varkappa_t$ & Undiscounted foundation outlay (\$M), its discounted present value with foundation maintenance, and annual foundation maintenance (\$M per year). \\
$b_{\rm ind},b_{\rm sh}$ & Independent and shared marginal build cost per agent (\$M); $b_{{\rm ind},u},b_{{\rm sh},u}$ and expenditure year $\tau_u$ when heterogeneous. \\
$\Delta C_{\rm reuse},\Delta C_{{\rm reuse},d}$ & Reuse cost dividend, undiscounted and discounted, Eqs.~\eqref{eq:reuse} and~\eqref{eq:reusediscounted}. \\
$W,\lambda,\ell_{W,\lambda}(t)$ & Rollout window, readiness lag (years) and lagged annual productive fraction, Eq.~\eqref{eq:lagged}; $W_{\rm sh}(\mu)=n(1-0.35\mu)$ for Shared. \\
$\bar B_u,\bar B_{{\rm res},u},\bar V_u$ & Rescaled per-agent build, residual and annual gross value anchors of Table~\ref{tab:portfolio} (\$M); distinct from the sampled $B_u$, $B_{{\rm res},u}$ and gross value of the v2 draws. \\
$\phi_u,\bar\phi,\phi_0$ & Illustrative commercial fit score of agent $u$, its unweighted mean (0.909), and the central commercial value parameter (0.92 at baseline). \\
$\varepsilon_{\rm fit},s_{{\rm buy},u}$ & Fit shock and clipped commercial delivered-value multiplier, Eq.~\eqref{eq:fitmult}. \\
$z_u,\Pi^{\rm sh}_u,\Pi^{\rm buy}_u,\delta_u$ & Buy indicator, discounted agent net contributions before shared fixed costs under Shared and Buy sourcing, and their difference (\$M). \\
$J,H_{\rm mix}$ & Present values of the annual license $L$ and of the mixed coordination cost (\$M). \\
$\zeta_{\rm val},\zeta_{\rm cost},\zeta_{\rm real},\zeta_{\rm sh}$ & Common portfolio-wide multipliers on gross value, cost, benefit realisation, and shared foundation and license in the reported experiment. \\
$Y_{\rm with},Y_{\rm without},K_{\rm res}$ & Opportunity value with and without a reusable capability, and reservation cost, in the option-value formulation of Section~\ref{sec:assignment}. \\
$k,\chi_{u,m},\eta_k,\mathcal V,\mathcal C,\Phi,\mathcal L$ & Capability index, mode and capability indicators, and value, cost, outlay and license terms of the general formulation, Eq.~\eqref{eq:general}. \\
\bottomrule
\end{longtable}

Capacity value ($r_u H^{\rm net}_{m,u}$) is a valuation of recovered employee time, whether or not payroll changes. Cash-releasing savings require a documented decrease in spending or a funded capacity substitution. Direct external payments avoided are closer to cash, but need a counterfactual purchase record. Expected avoided losses need an incremental incident baseline, severity evidence and explicit subtraction of agent-introduced harm. We do not label a sum containing unconverted capacity as financial NPV. When financial NPV is computed, the model must carry only accepted cash-flow terms, with the accounting treatment disclosed. Discounted economic net value can still support prioritisation when capacity is genuinely useful, but its scale must not be presented as a cash return.

\section{Synthetic inputs and capability assumptions}\label{app:inputs}
The original simulation draws independent triangular inputs at use-case level unless stated otherwise. A triangular triple is written low/mode/high (L/M/H). The synthetic firm has 6,000 employees with a common platform seat fee; use-case user counts overlap and sum to 7,555. The platform is assumed to have connectors for all listed non-custom source systems, inherited document permissions, hybrid search, configurable workflows, a chat interface, citations, analytics and administrator controls. Its ability to meet each use case's freshness, ACL and host-application requirements was \emph{assumed}, not tested. Custom-source work, missing connector semantics and extra integration are tested only in the new analytic gap scenario.

\begin{table}[!ht]\centering\small
\caption{Portfolio-level v2 assumptions. All prices and ranges are illustrative.}
\begin{tabularx}{\textwidth}{@{}p{0.34\textwidth}Y@{}}
\toprule Input & Assumption \\
\midrule
Labour and productive time & \$130 per hour; 150 productive hours per FTE-month; 8 hours per person-day. \\
Team multiplier & $\operatorname{Tri}(0.75,1,1.4)$ on modal team size anchored to LLM person-days. \\
In-house running cost & $\operatorname{Tri}(15,30,60)$ dollars per active user-year, plus $\operatorname{Tri}(12,24,48)$ thousand dollars per agent-year. \\
Maintenance & 20\% of deployed build or residual cost per year. \\
Platform license & \$1.62M per year, 6,000 seats at an assumed \$270. Platform LLM usage is assumed included. \\
Residual multiplier & $M\sim\operatorname{Tri}(0.8,1.1,2.0)$, one portfolio-wide draw; baseline caps residual cost at the in-house engineering base. \\
Value factor and rollout & $s\sim\operatorname{Tri}(0.80,0.95,1.00)$; $n\sim\operatorname{Tri}(2.5,3,4)$ years; $P\sim\operatorname{Tri}(0.75,1,2)$ years. \\
Fee escalation, discount, horizon & Baseline $a=0$; real $d=0.08$; six years. Fee escalation 5\% in sensitivity grid. \\
Simulation/stress & 100,000 baseline draws, seed 20261130; lognormal cost multiplier with $\sigma=0.7$ and Iman--Conover rank correlation $\rho=0.5$ in combined stress. \\
\bottomrule
\end{tabularx}
\end{table}

\subsection*{Original baseline calculation chain}
These equations define the saved v2 stochastic baseline and are separate from the proposed measured-value model in Eq.~\eqref{eq:generalvalue}. Let $\widehat E_u=E_{c,u}+E_{1,u}$ denote the selected in-house person-day summary, $D_u^{\rm mode}$ its modal build duration in months, $h_m=150$ productive hours per FTE-month, $r=\$130$ per hour, and $C_u$ monthly build cloud/LLM spend. The modal staffing anchor and sampled engineering base are
\begin{equation}\label{eq:baselinebuild}
f_u=\frac{8\widehat E_u}{h_mD_u^{\rm mode}},\qquad F_u=f_u\xi_u,\quad \xi_u\sim\operatorname{Tri}(0.75,1,1.4),\qquad G_u=(rh_mF_u+C_u)D_u.
\end{equation}
$D_u$ and $C_u$ are separate use-case triangular draws from Table~\ref{tab:inputbuild}. Thus $f_uD_u^{\rm mode}h_m/8=\widehat E_u$ at the modal staffing multiplier, while sampled duration and staffing jointly change labour cost. The original baseline assigns the same ratio to build-phase cloud spend as to engineering labour when pricing residual work:
\begin{equation}\label{eq:baselineresidual}
B_u=G_u,\qquad B_{{\rm res},u}=G_u\min(q_uM,1),\qquad M\sim\operatorname{Tri}(0.8,1.1,2.0),
\end{equation}
with one shared $M$ drawn per portfolio. The cap applies before the separate stress multipliers. Scaling cloud spend by $q_uM$ assumes cloud use follows person-days; actual infrastructure costs could differ and should be measured. The cap restricts baseline residual cost to $G_u$, but it does not guarantee stress-case $B_{{\rm res},u}^{\rm stress}\leq B_u^{\rm stress}$ after different multipliers are applied.

Let $U_u$ be target users, $A_u$ their active-adoption fraction, $c_u\sim\operatorname{Tri}(15,30,60)$ dollars per active user-year, and $c_{{\rm fix},u}\sim\operatorname{Tri}(12,24,48)$ thousand dollars per agent-year. The original annual in-house running cost is
\begin{equation}\label{eq:baselinerun}
R_u=U_uA_uc_u+c_{{\rm fix},u}.
\end{equation}
For gross annual value, let $H_u$ be hours saved per active user, $W_u$ their loaded hourly value, $Q_u$ duplicate items avoided, $C_{{\rm dir},u}$ direct external cost per item, $L_{{\rm hr},u}$ internal hours per item, $W'_u$ their hourly value, $I_u$ baseline incidents, $S_u$ cost per incident and $\rho_u$ the fractional incident reduction. The sampled products are
\begin{align}\label{eq:baselinevalue}
V_{{\rm time},u}&=U_uA_uH_uW_u,&
V_{{\rm dup},u}&=Q_u(C_{{\rm dir},u}+L_{{\rm hr},u}W'_u),&
V_{{\rm risk},u}&=I_uS_u\rho_u.
\end{align}
In every paired draw, $B=\sum_u B_u$, $B_{\rm res}=\sum_u B_{{\rm res},u}$, $R=\sum_u R_u$ and $V_1=\sum_u(V_{{\rm time},u}+V_{{\rm dup},u}+V_{{\rm risk},u})$; the original platform value is $V_2=sV_1$. The same $A_u$ feeds time value and running cost. This calculation assumes full realisation, no overlap subtraction and no review or agent-error deduction. The triangular ranges below supply its per-use-case inputs.

\subsection*{Portfolio requirements and numeric ranges}
Tables~\ref{tab:portfolioagents} and~\ref{tab:portfoliorequirements} map every ID to its workload. All named sources are treated as covered by the baseline platform assumption unless clearly custom; availability and requirement compliance were not observed. The four following tables reproduce every use-case triangular input range from \texttt{synthetic\_use\_cases\_v2.csv}. Monetary units and ratios are stated in each caption. The machine-readable specifications remain in \texttt{llm\_decomposition/use\_case\_specs.json}.

{\footnotesize\setlength{\tabcolsep}{3pt}
\begin{longtable}{@{}P{0.07\textwidth}P{0.39\textwidth}P{0.46\textwidth}@{}}
\caption{Synthetic agent portfolio: function and principal source systems (generic functional labels replace vendor product names).}\label{tab:portfolioagents}\\
\toprule ID & Agent and function & Source systems \\
\midrule\endfirsthead
\toprule ID & Agent and function & Source systems \\
\midrule\endhead
UC-01 & IT Incident Triage \& Runbook Resolver (IT Operations) & IT service-desk tickets and configuration management database (CMDB); log-analytics alerts; knowledge-wiki runbooks; enterprise-messaging incident channels. \\
UC-02 & Cloud Security \& Architecture Policy Advisor (IT and Information Security) & Code-repository documentation and infrastructure as code (IaC); knowledge-wiki standards; governance, risk and compliance (GRC) tool controls; work-tracking security exceptions. \\
UC-03 & Commercial Contract Clause \& Redline Reviewer (Legal and Compliance) & Contract lifecycle management (CLM) tool; legal enterprise document library; document and portable document format (PDF) clause playbooks. \\
UC-04 & Regulatory Filing \& Audit Evidence Synthesizer (Legal and Compliance) & Enterprise document library policies; regulatory-reporting tool; finance enterprise resource planning (ERP) exports; knowledge-wiki controls. \\
UC-05 & Financial Close \& Variance Commentary Agent (Finance and Financial Planning and Analysis (FP\&A)) & Enterprise ERP; financial-planning tool exports; enterprise document library close decks; enterprise-messaging finance channels. \\
UC-06 & Strategic Procurement \& Tail-Spend Intelligence (Finance and Procurement) & Spend-management and procurement-portal requisitions, purchase orders (POs), contracts and suppliers; enterprise document library contract PDFs. \\
UC-07 & Supplier Risk \& Disruption Response Coordinator (Supply Chain) & ERP supply advisories; supplier portal; enterprise email and messaging; enterprise document library playbooks. \\
UC-08 & S\&OP Scenario \& Inventory Allocation Assistant (Supply Chain) & Supply-planning tool exports; enterprise document library S\&OP decks; work-tracking planning actions; enterprise-messaging channels. \\
UC-09 & Enterprise Policy \& Total Rewards Concierge (Human Resources) & HR-system policy documents; enterprise document library intranet; regional policy PDFs (about 30 countries). \\
UC-10 & Talent Acquisition \& Onboarding Copilot (Human Resources) & Recruiting applicant-tracking system (ATS); knowledge-wiki onboarding; shared cloud-storage templates; enterprise messaging. \\
UC-11 & Tier-2 Customer Escalation \& Root-Cause Agent (Customer Support) & Customer relationship management (CRM) customer-service and help-desk tools; work-tracking bugs; release notes. \\
UC-12 & Enterprise RFP \& Security Questionnaire Assembler (Revenue Operations) & Sales CRM opportunities; enterprise document library prior RFPs and win-loss notes; trust centre; knowledge-wiki product documentation. \\
\bottomrule
\end{longtable}}

{\footnotesize\setlength{\tabcolsep}{3pt}
\begin{longtable}{@{}P{0.07\textwidth}P{0.17\textwidth}P{0.43\textwidth}P{0.25\textwidth}@{}}
\caption{Material freshness, access/citation and host-interface requirements from the use-case specifications.}\label{tab:portfoliorequirements}\\
\toprule ID & Freshness & ACL and citation requirement & User interface \\
\midrule\endfirsthead
\toprule ID & Freshness & ACL and citation requirement & User interface \\
\midrule\endhead
UC-01 & Tickets/alerts within 15 min; runbooks daily. & IT service-desk groups and knowledge-wiki spaces; hide restricted security operations (SecOps) incidents. Link each recommendation to its runbook or ticket. & IT service-desk ticket sidebar and chat. \\
UC-02 & Standards/controls daily; pull requests (PRs) on event. & Code-repository roles; GRC exceptions only to information security (InfoSec) and requester. Cite control ID and standard section. & Chat and automated PR comment/webhook. \\
UC-03 & CLM daily; playbooks on change. & Matter-level CLM access; privileged material only to Legal. Cite playbook clause and precedent. & Document-editor side pane and chat. \\
UC-04 & Daily. & Audit-period/entity access; finance exports only to Finance/Internal Audit. Cite every claim. & Search and generated Markdown or document dossier. \\
UC-05 & Daily during close; weekly otherwise. & ERP cost-centre and entity roles. Cite source ledger or close deck for each figure. & Chat and variance-report template. \\
UC-06 & Daily. & Business-unit contract/pricing visibility. Cite contract or PO for each match. & Search-first interface and benchmark summary. \\
UC-07 & Alerts within 1 hour; master data daily. & Plant/region roles; commercial terms only to Procurement. Cite source and timestamp for each fact. & Alert triage view and action playbook. \\
UC-08 & Weekly per S\&OP cycle. & Region/product-line roles. Cite S\&OP cycle and deck. & Conversational workspace. \\
UC-09 & Daily. & Country, legal-entity and employee-group policy access. Cite exact regional handbook section. & Intranet portal and enterprise-messaging bot. \\
UC-10 & Daily. & Candidate data only to the requisition's hiring team. Cite competency rubric. & Chat and role-kit generator. \\
UC-11 & Cases within 15 min; bugs/release notes hourly. & Account-level roles; mask customer personally identifiable information (PII) outside account team. Cite article or bug ID. & Embedded CRM case view and summary. \\
UC-12 & Daily. & Opportunity-level roles; restricted security documents. Cite verified source per answer. & Questionnaire autofill and chat. \\
\bottomrule
\end{longtable}}

{\footnotesize
\begin{longtable}{@{}lrrrrr@{}}
\caption{Use-case size and construction ranges. Duration is months; monthly build cloud/LLM spend is in US dollars. The day and ratio columns come from the original LLM stopping-window summary.}\label{tab:inputbuild}\\
\toprule ID & Users & In-house days & Residual ratio & Months L/M/H & Cloud \$/mo L/M/H \\
\midrule\endfirsthead
\toprule ID & Users & In-house days & Residual ratio & Months L/M/H & Cloud \$/mo L/M/H \\
\midrule\endhead
UC-01 & 320 & 215 & 38.3\% & 6/9/13 & 2500/4200/7000 \\
UC-02 & 180 & 145 & 42.4\% & 5/8/12 & 2000/3500/5800 \\
UC-03 & 95 & 207 & 44.1\% & 7/10/14 & 2200/3800/6500 \\
UC-04 & 140 & 180 & 43.0\% & 6/8.5/12 & 1800/3200/5200 \\
UC-05 & 260 & 168 & 45.8\% & 7/10/14.5 & 2600/4400/7200 \\
UC-06 & 150 & 133 & 40.0\% & 5/7.5/11 & 1800/3000/4800 \\
UC-07 & 220 & 189 & 46.0\% & 6.5/9.5/13.5 & 2400/4000/6600 \\
UC-08 & 190 & 134 & 43.1\% & 5.5/8/11.5 & 2000/3400/5600 \\
UC-09 & 4500 & 205 & 50.4\% & 5/7.5/11 & 3000/5200/8500 \\
UC-10 & 310 & 143 & 43.0\% & 4.5/6.5/9.5 & 1500/2600/4200 \\
UC-11 & 650 & 159 & 43.0\% & 6.5/9.5/13.5 & 2800/4800/8000 \\
UC-12 & 540 & 168 & 47.6\% & 6/9/13 & 2500/4200/7000 \\
\bottomrule
\end{longtable}
}

{\footnotesize
\begin{longtable}{@{}lrrr@{}}
\caption{Time-saving input ranges by use case. Adoption is percent of target users; hours are saved per active user-year before review and correction; loaded rate is dollars per hour. These are potential-capacity assumptions.}\label{tab:inputtime}\\
\toprule ID & Adoption $\%$ L/M/H & Hours/user-yr L/M/H & Rate $\$/h$ L/M/H \\
\midrule\endfirsthead
\toprule ID & Adoption $\%$ L/M/H & Hours/user-yr L/M/H & Rate $\$/h$ L/M/H \\
\midrule\endhead
UC-01 & 55/72/88 & 24/38/56 & 68/82/98 \\
UC-02 & 50/68/82 & 20/32/48 & 85/102/122 \\
UC-03 & 60/76/90 & 30/46/68 & 105/130/160 \\
UC-04 & 55/70/85 & 22/35/52 & 78/95/115 \\
UC-05 & 52/68/84 & 24/36/54 & 72/88/106 \\
UC-06 & 50/66/80 & 18/28/42 & 65/78/94 \\
UC-07 & 50/65/82 & 20/32/46 & 64/76/92 \\
UC-08 & 48/64/78 & 18/28/42 & 66/80/96 \\
UC-09 & 42/58/74 & 4.5/7.5/11.5 & 58/72/88 \\
UC-10 & 50/66/82 & 16/26/38 & 58/70/85 \\
UC-11 & 58/74/88 & 22/34/50 & 52/64/78 \\
UC-12 & 56/72/86 & 20/32/46 & 74/90/110 \\
\bottomrule
\end{longtable}
}

{\footnotesize
\begin{longtable}{@{}lrrrr@{}}
\caption{Duplicate-work input ranges. Items are annual avoided duplicates; direct cost is dollars per item; internal hours and loaded rate are per item. The original simulation adds direct and internal components without overlap adjustment.}\label{tab:inputduplicate}\\
\toprule ID & Items/yr L/M/H & Direct $\$/item$ L/M/H & Internal h/item L/M/H & Rate $\$/h$ L/M/H \\
\midrule\endfirsthead
\toprule ID & Items/yr L/M/H & Direct $\$/item$ L/M/H & Internal h/item L/M/H & Rate $\$/h$ L/M/H \\
\midrule\endhead
UC-01 & 25/45/70 & 800/1500/2800 & 16/26/40 & 68/82/98 \\
UC-02 & 18/32/50 & 1500/3200/5500 & 20/32/48 & 85/102/122 \\
UC-03 & 30/52/80 & 4500/8200/14000 & 10/18/28 & 105/130/160 \\
UC-04 & 20/36/55 & 3000/6000/10500 & 24/38/56 & 78/95/115 \\
UC-05 & 24/40/60 & 1000/2200/4000 & 18/30/45 & 72/88/106 \\
UC-06 & 28/48/75 & 5500/10500/18000 & 12/20/32 & 65/78/94 \\
UC-07 & 16/28/44 & 2000/4000/7000 & 18/28/42 & 64/76/92 \\
UC-08 & 15/26/40 & 1200/2500/4500 & 20/32/48 & 66/80/96 \\
UC-09 & 40/75/120 & 200/500/1000 & 6/10/16 & 55/68/82 \\
UC-10 & 30/50/75 & 500/1200/2200 & 8/14/22 & 58/70/85 \\
UC-11 & 45/80/125 & 600/1400/2500 & 10/16/24 & 52/64/78 \\
UC-12 & 35/60/95 & 1200/2500/4500 & 14/22/34 & 74/90/110 \\
\bottomrule
\end{longtable}
}

{\footnotesize
\begin{longtable}{@{}lrrr@{}}
\caption{Incident input ranges. Counts are baseline incidents per year; cost is thousands of dollars per incident; reduction is percent. The original simulation does not subtract new agent errors.}\label{tab:inputrisk}\\
\toprule ID & Incidents/yr L/M/H & Cost $\$K$/incident L/M/H & Reduction $\%$ L/M/H \\
\midrule\endfirsthead
\toprule ID & Incidents/yr L/M/H & Cost $\$K$/incident L/M/H & Reduction $\%$ L/M/H \\
\midrule\endhead
UC-01 & 8/14/22 & 35/62/105 & 15/28/42 \\
UC-02 & 4/8/14 & 45/85/150 & 18/30/45 \\
UC-03 & 5/9/15 & 50/95/175 & 20/32/48 \\
UC-04 & 3/6/11 & 40/78/140 & 20/35/50 \\
UC-05 & 4/8/13 & 30/58/98 & 18/30/44 \\
UC-06 & 6/11/18 & 25/48/82 & 15/26/40 \\
UC-07 & 7/12/19 & 42/78/135 & 15/25/38 \\
UC-08 & 5/9/15 & 28/52/90 & 14/24/36 \\
UC-09 & 6/12/20 & 12/24/42 & 20/34/48 \\
UC-10 & 4/8/14 & 18/32/55 & 15/25/38 \\
UC-11 & 10/18/28 & 22/42/75 & 18/30/44 \\
UC-12 & 5/10/16 & 30/56/96 & 16/28/42 \\
\bottomrule
\end{longtable}
}

\section{LLM protocol and repeatability}\label{app:estimator}
The decomposition prompt asked for three disjoint work-package sets and a person-day estimate per task. It assumed a new in-house service for each agent and a commercial platform with connectors for every listed non-custom source. Ten JavaScript Object Notation (JSON) pass files encoded in 8-bit Unicode Transformation Format (UTF-8) contain a \texttt{pass\_id}, task arrays and assumptions. The companion \texttt{decomposition\_summary.json} records a task-count tolerance of 2 and residual-ratio tolerance of 0.03. A use case is marked stable at the first three-pass run in which both adjacent transitions meet both tolerances. Those thresholds limit local variation in count and relative effort; they do not test absolute person-days, task equivalence or truth.

For one actual pass, write $N_{c,u}$, $N_{1,u}$ and $N_{2,u}$ for its disjoint task counts. The original three diagnostics are shared-task overlap (TO), task-count residual (TR) and effort-overlap residual (EO):
\begin{equation}\label{eq:overlapratios}
TO_u=\frac{N_{c,u}}{N_{c,u}+N_{1,u}+N_{2,u}},\qquad
TR_u=\frac{N_{c,u}+N_{2,u}}{N_{c,u}+N_{1,u}},\qquad
EO_u=\frac{E_{c,u}+E_{2,u}}{E_{c,u}+E_{1,u}}=q_u.
\end{equation}
Let $\bar e_{{\rm inh},u}=(E_{c,u}+E_{1,u})/(N_{c,u}+N_{1,u})$ and $\bar e_{{\rm plat},u}=(E_{c,u}+E_{2,u})/(N_{c,u}+N_{2,u})$ be the \emph{whole-option} average person-days per task. Then $EO_u=TR_u\bar e_{{\rm plat},u}/\bar e_{{\rm inh},u}$ exactly; $EO_u<TR_u$ if and only if the platform option's whole-task average is smaller. Comparing only the two exclusive-task categories is insufficient. Across use cases, the original separately summarised means are $TO=29.1\%$, $TR=58.4\%$ and $EO=43.9\%$. Because counts, days and ratios were each summarised by separate medians, these portfolio summaries are descriptive distributions and need not correspond to one coherent pass; UC-09's median common-task count is fractional.

\subsection*{Exact estimator prompt}
The following is the prompt stored in \texttt{llm\_decomposition/decomposition\_prompt.md}; the filename for the specification and output path were supplied at execution. Line wrapping in this typeset listing does not change the stored source.
\lstset{basicstyle=\ttfamily\scriptsize,breaklines=true,breakatwhitespace=true,columns=fullflexible,frame=single,literate={–}{{--}}1}
\begin{lstlisting}
You are an experienced enterprise solution architect estimating the work needed to deliver AI agents in a large company. Work independently: do not open, search or read any files other than the use-case specification file named below, and do not look for earlier estimates.

## Context

The company is evaluating two ways of delivering each agent:

- **Option 1 – Bespoke internal build.** An internal team builds the agent as its own production service on a hyperscaler LLM API with open-source orchestration libraries. There is NO existing shared enterprise search index, connector library or agent platform; everything the agent needs (data connectors, document parsing and chunking, permission/ACL synchronisation, indexing and retrieval, orchestration, guardrails and citations, user interface or integration into the host application, evaluation harness, logging/monitoring, security hardening, deployment pipeline) must be built for this agent.
- **Option 2 – Commercial agent platform.** The company has licensed an enterprise search and low-code agent platform that already provides: pre-built connectors for common SaaS systems (including all systems listed in the specifications unless a source is clearly custom), permission-aware indexing that inherits source-system ACLs, hybrid search, a configurable agent/workflow builder, built-in chat UI and common embedding options, citation controls, usage analytics and admin/governance features. Internal staff still have to configure, test and roll out each agent.

## Task

For EACH use case in the specification file, decompose delivery into three disjoint sets of tasks:

1. **common** – tasks required under BOTH options (e.g. requirements and scoping, domain prompt/rubric design, evaluation dataset creation with subject-matter experts, evaluation runs, security/privacy/legal review, user acceptance testing, training and change management). Include whatever applies; this list is illustrative, not prescriptive.
2. **opt1** – tasks required ONLY for the bespoke build (Option 1).
3. **opt2** – tasks required ONLY for the platform approach (Option 2), i.e. platform-specific setup and configuration that has no Option 1 equivalent.

For every task give an effort estimate in **person-days** (one experienced practitioner, 8-hour day), as a realistic most-likely value for a production-quality deliverable in a large enterprise. Tasks should be discrete work packages; choose whatever granularity you consider appropriate. Do not count the same work twice across the sets.

Base your estimates only on the specification for that use case (scope, users, data sources, freshness, ACL policy, citation policy, user experience). Use your own professional judgement; there is no target answer.

## Output

Write a single JSON file (UTF-8, valid JSON, no comments) to the output path you are given, with this structure:

```json
{
  "pass_id": <integer you are given>,
  "use_cases": [
    {
      "id": "UC-01",
      "common": [{"task": "short description", "days": <number>}, ...],
      "opt1":   [{"task": "short description", "days": <number>}, ...],
      "opt2":   [{"task": "short description", "days": <number>}, ...],
      "key_assumptions": "one or two sentences"
    },
    ...
  ]
}
```

Include all twelve use cases. After writing the file, reply only with "done" and the path.
\end{lstlisting}

\subsection*{One actual pass: UC-01}
The next table transcribes pass 01 for the incident-triage agent, with vendor product names replaced by the generic system labels of Appendix~\ref{app:inputs} and all person-day values unchanged. It is one actual generated decomposition, not the later median summary. Its common, in-house-only and platform-only totals are 66, 164 and 26 days, respectively; thus the in-house option totals 230 days and the platform 92 days in this pass. The platform's 15-minute crawl and IT service-desk embedding are assumptions to test, not observed capabilities.

{\footnotesize
\begin{longtable}{@{}p{0.17\textwidth}p{0.70\textwidth}r@{}}
\caption{Complete UC-01 decomposition from logged pass 01 (person-days; vendor names replaced with generic system labels).}\label{tab:workedpass}\\
\toprule Option & Work package & Days \\
\midrule\endfirsthead
\toprule Option & Work package & Days \\
\midrule\endhead
Both & Requirements, scoping and success metrics with IT operations leads & 8 \\
Both & Domain prompt design for root-cause hypotheses and resolution-note drafting & 8 \\
Both & ACL policy definition with IT service-desk and knowledge-wiki owners, including SecOps exclusion rules & 4 \\
Both & Evaluation dataset from historical priority-1 to priority-3 (P1--P3) incidents with subject-matter experts (SMEs) & 12 \\
Both & Evaluation runs and quality iteration & 8 \\
Both & Security, privacy and risk review & 6 \\
Both & User acceptance testing (UAT) & 8 \\
Both & Training and change management for 320 IT staff & 6 \\
Both & Pilot rollout and hypercare & 6 \\
In-house only & Solution architecture and technical design & 8 \\
In-house only & IT service-desk connector (tickets and CMDB) & 12 \\
In-house only & Log-analytics alert-summary connector & 8 \\
In-house only & Knowledge-wiki runbook connector & 8 \\
In-house only & Enterprise-messaging incident-channel connector & 8 \\
In-house only & Document parsing and chunking pipeline & 8 \\
In-house only & ACL synchronisation (assignment groups, spaces, SecOps restriction) & 12 \\
In-house only & Near-real-time incremental ingestion (15-minute service-level agreement (SLA)) & 10 \\
In-house only & Embedding, indexing and hybrid retrieval & 12 \\
In-house only & Agent orchestration (similar incidents, root-cause analysis (RCA), next steps, draft note) & 15 \\
In-house only & Guardrails and mandatory citation enforcement & 8 \\
In-house only & IT service-desk ticket sidebar application & 12 \\
In-house only & Standalone chat interface & 10 \\
In-house only & Automated evaluation harness & 8 \\
In-house only & Logging, monitoring and alerting & 6 \\
In-house only & Security hardening and penetration test remediation & 8 \\
In-house only & Infrastructure and continuous integration and continuous delivery (CI/CD) deployment pipeline & 8 \\
In-house only & Operational runbook and support handover & 3 \\
Platform only & Configure and validate four pre-built connectors & 6 \\
Platform only & Configure 15-minute crawl schedules and verify freshness & 2 \\
Platform only & Validate inherited permissions and configure SecOps exclusion rule & 4 \\
Platform only & Build agent workflow in low-code builder & 6 \\
Platform only & Embed platform agent in IT service-desk ticket view & 4 \\
Platform only & Configure chat UI and citation settings & 2 \\
Platform only & Usage analytics and governance setup & 2 \\
\bottomrule
\end{longtable}
}

\subsection*{What the logs establish}
The files record ten numbered estimates. The original manuscript retrospectively names Claude Opus 5.5, fresh sessions and service-default settings, but the JSON logs themselves have no execution timestamps, service response IDs, model field, recorded sampling settings, validation history or prompt/specification hashes. The claim of session isolation cannot be independently reconstructed from these artifacts. A repeat study should capture Coordinated Universal Time (UTC) timestamp, exact model and interface, run identifier, prompt and specification digests, exposed settings, validation failures and repairs in an append-only record at execution.

\begin{table}[!ht]\centering\small
\caption{Absolute-effort repeatability across ten logged passes. ``Early'' is the original stopping-window median, or ten-pass median for UC-09. ``All'' is the ten-pass median. Ranges are minimum--maximum across all ten passes. Later out-of-band counts compare post-stop passes with the accepted count and effort-ratio bands. Separate medians need not describe one pass.}
\label{tab:allpass}
\begin{tabular}{@{}lrrrrrr@{}}
\toprule & \multicolumn{3}{c}{In-house days} & \multicolumn{3}{c}{Platform days} \\
\cmidrule(lr){2-4}\cmidrule(lr){5-7}
ID & Early & All & Range & Early & All & Range \\
\midrule
UC-01 & 215 & 204 & 157--246 & 82 & 77.5 & 61--96 \\
UC-02 & 145 & 169.5 & 136--209 & 61.5 & 69.5 & 53--85 \\
UC-03 & 207 & 171.5 & 132--222 & 88 & 78 & 60--109 \\
UC-04 & 180 & 174.5 & 136--214 & 76 & 74 & 58--97 \\
UC-05 & 168 & 185.5 & 145--223 & 77 & 83.5 & 65--100 \\
UC-06 & 133 & 145 & 113--183 & 55 & 56.5 & 45--73 \\
UC-07 & 189 & 181 & 138--221 & 87 & 83.5 & 65--107 \\
UC-08 & 134 & 148.5 & 118--188 & 61 & 62.5 & 46--81 \\
UC-09 & 205 & 205 & 168--244 & 106.5 & 106.5 & 91--119 \\
UC-10 & 143 & 156.5 & 121--190 & 62 & 64.5 & 51--78 \\
UC-11 & 159 & 184 & 148--223 & 68 & 82 & 64--95 \\
UC-12 & 168 & 174.5 & 146--222 & 81 & 81 & 69--102 \\
\midrule
Sum of row medians & 2,046 & 2,099.5 & -- & 905 & 919 & -- \\
\bottomrule
\end{tabular}
\end{table}

Later passes leave the accepted count/effort-ratio band for UC-02, 03, 05, 08 and 10 once each, and UC-12 four times; five other stopped use cases remain inside it. UC-09 has no post-stop passes because it never satisfies the rule. More importantly, the in-house absolute-day range across ten passes is broad even where the effort ratio remains locally stable. For a transparent \emph{estimator sensitivity diagnostic}, we scale each saved use-case mean build and residual cost by its all-pass/early-stop median-day ratio, leaving other mean inputs fixed. This proportional-cost proxy changes the six-year mean-input advantage from $+\$2.046$M to $+\$2.115$M; it does not change its sign. This is neither a coherent new task decomposition nor a stochastic rerun: the v2 cost model includes cloud spend and a residual cap that do not scale linearly with effort.

\section{Derivations and threshold conventions}\label{app:derivations}
For uniform rollout over $W$ years, define $G_W(x)=x^2/(2W)$ when $0\leq x\leq W$ and $G_W(x)=x-W/2$ when $x>W$. Then $\ell_W(t)=G_W(t+1)-G_W(t)$ and $\beta_W(t)=[\min(t+1,W)-\min(t,W)]/W$ for $t<W$, zero otherwise. For horizon $T\geq W$, $\sum_t\ell_W(t)=T-W/2$ and $\sum_t\beta_W(t)=1$. Uniform rollout is a modelling convention, not a delivery forecast.

At zero escalation and zero discount, subtracting the two annual streams gives
\begin{align}\label{eq:closed}
\Delta_0(T)={}&V_2(T-P/2)-V_1(T-n/2)
+(0.2B+R)(T-n/2)\\
&+B-B_{\rm res}[1+0.2(T-P/2)]-TL.\nonumber
\end{align}
If $V_1=V$ and $V_2=sV$, the platform wins in this deterministic calculation when
\begin{equation}\label{eq:license}
L<L^*(T)=\frac{V[s(T-P/2)-(T-n/2)]+(0.2B+R)(T-n/2)+B-B_{\rm res}[1+0.2(T-P/2)]}{T}.
\end{equation}
At $s=1$ the value term in Eq.~\eqref{eq:closed} reduces exactly to $V(n-P)/2$. After both portfolios are live, its slope is $V_2-V_1+0.2(B-B_{\rm res})+R-L$. If that slope is negative and $\Delta_0(T)>0$, the linear post-deployment crossover occurs at $T^*=T-\Delta_0(T)/\gamma$. The reported 6.6 years uses input means and assumes constant conditions beyond Year 6; it is neither a simulated median nor a measured product life.

For discounting, let $\widetilde{\ell}_W=\sum_{t=0}^{T-1}\ell_W(t)/(1+d)^{t+1}$, $\widetilde{\beta}_W=\sum_t\beta_W(t)/(1+d)^{t+1}$, and $\widetilde{\kappa}=\sum_t(1+a)^{\max(0,t-1)}/(1+d)^{t+1}$. The fixed-input DENV advantage is
\begin{equation}\label{eq:discounted}
\Delta_d=V_2\widetilde{\ell}_P-V_1\widetilde{\ell}_n+B\widetilde{\beta}_n+(0.2B+R)\widetilde{\ell}_n-B_{\rm res}(\widetilde{\beta}_P+0.2\widetilde{\ell}_P)-L\widetilde{\kappa}.
\end{equation}
With $V_2=sV_1$, the fixed-input break-even share is the right-hand side of Eq.~\eqref{eq:discounted} at $s=0$, negated and divided by $V_1\widetilde{\ell}_P$. The original 86\% contour instead averages the other stochastic inputs at fixed $P=1$ before solving. In the v2 model, the undiscounted mean advantage can be evaluated at input means because the relevant product terms pair independent inputs; this equality does not generally carry over to discounted nonlinear timing or changed dependencies. Correlation among use cases can widen portfolio intervals without changing each marginal mean. The combined stress case changes both marginal costs and dependence, so its 70\% win fraction cannot be attributed to either mechanism separately from the saved output.

\subsection*{Original stress and sensitivity procedures}
The original baseline draws per-use-case triangular inputs independently, apart from the portfolio-wide $M$, $s$, $n$ and $P$ and the within-use-case reuse of $A_u$ in value and running cost. Its combined stress case draws separate lognormal factors $\Omega_{m,u}=\exp(0.7Z_{m,u})$ with median one for the two build-cost streams. In that case, $B_u^{\rm stress}=G_u\Omega_{1,u}$ and $B_{{\rm res},u}^{\rm stress}=G_u\min(q_uM,1)\Omega_{2,u}$. The baseline cap therefore acts before the platform multiplier and does not cap the stressed platform cost against the separately stressed bespoke cost. Iman--Conover reordering targets rank correlation 0.5 \emph{across the 12 use cases within each} of seven input matrices: FTEs, build duration, monthly cloud spend, adoption, hours saved, $\Omega_1$ and $\Omega_2$. It does not impose that correlation on loaded value rates, duplicate-work inputs, incident inputs or across these seven variable types. The retained stress result combines the two mechanisms; no separate stochastic tail-only or correlation-only result was saved.

The original one-at-a-time tornado uses 50,000 common draws, fixes one chosen input at its stated low or high setting, recomputes the mean paired six-year DENV advantage and orders inputs by the difference across those settings. It is a range-specific local comparison, not a global variance decomposition. The value-share/rollout map uses those same 50,000 draws while fixing $s$ and $P$ on an 11-by-9 grid ($s=0.75$ to $1.00$, $P=0.5$ to $2.5$ years); other inputs keep their sampled values. Its zero-mean-advantage contour is a discounted \emph{expected-value} boundary, not a 50\%-win-probability boundary. The approximately 86\% share quoted at $P=1$ year is read under that convention.

\section{Detailed results and robustness}\label{app:results}
The saved v2 baseline estimates annual gross value of \$13.346M at full deployment: \$7.538M time/capacity, \$3.359M avoided duplicate work and \$2.449M avoided incidents. Using independent triangular means for the two duplicate-work components and preserving the saved total, the v3 helper allocates the duplicate term as approximately \$2.194M direct external cost and \$1.165M internal-hours value. This split is a deterministic reconstruction, not an additional Monte Carlo observation. The mean-input cost parameters are $B=\$2.776$M, $B_{\rm res}=\$1.591$M and $R=\$0.502$M annually. The triangular mean rollout windows are $n=3.167$ and $P=1.25$ years; the mean value factor is $s=0.917$.

\begin{table}[!ht]\centering\small
\caption{Per-use-case v2 baseline: simulated median build cost, residual cost and annual gross economic value (\$K). Values are gross potential valuations; source input ranges appear in Appendix~\ref{app:inputs}.}\label{tab:perusecase}
\begin{tabular}{@{}lrrrlrrr@{}}
\toprule ID & Build & Residual & Value & ID & Build & Residual & Value \\
\midrule
UC-01 & 282 & 137 & 1,200 & UC-07 & 253 & 148 & 831 \\
UC-02 & 194 & 104 & 881 & UC-08 & 181 & 99 & 561 \\
UC-03 & 273 & 153 & 1,396 & UC-09 & 273 & 175 & 1,672 \\
UC-04 & 231 & 126 & 915 & UC-10 & 180 & 99 & 582 \\
UC-05 & 239 & 139 & 958 & UC-11 & 227 & 124 & 1,555 \\
UC-06 & 174 & 89 & 1,029 & UC-12 & 230 & 139 & 1,624 \\
\bottomrule
\end{tabular}
\end{table}

\begin{table}[!ht]\centering\small
\caption{Complete original v2 license/escalation/discount grid. Expected six-year in-house and platform economic net values and paired advantage are in \$M. A 0\% discount row is an undiscounted total; an 8\% row is DENV. These are original Monte Carlo results, not the new analytic scenarios.}
\begin{tabular}{@{}rrrrrrr@{}}
\toprule $L$ (\$M/yr) & $a$ & $d$ & In-house & Platform & Advantage & Ahead \\
\midrule
1.20 & 0\% & 0\% & 51.51 & 55.26 & $+3.75$ & 82\% \\
1.20 & 0\% & 8\% & 37.24 & 41.22 & $+3.98$ & 89\% \\
1.20 & 5\% & 0\% & 51.51 & 54.63 & $+3.12$ & 78\% \\
1.20 & 5\% & 8\% & 37.24 & 40.79 & $+3.55$ & 86\% \\
1.62 & 0\% & 0\% & 51.51 & 52.74 & $+1.23$ & 63\% \\
1.62 & 0\% & 8\% & 37.24 & 39.28 & $+2.04$ & 74\% \\
1.62 & 5\% & 0\% & 51.51 & 51.89 & $+0.38$ & 55\% \\
1.62 & 5\% & 8\% & 37.24 & 38.70 & $+1.46$ & 68\% \\
2.20 & 0\% & 0\% & 51.51 & 49.26 & $-2.25$ & 30\% \\
2.20 & 0\% & 8\% & 37.24 & 36.60 & $-0.64$ & 43\% \\
2.20 & 5\% & 0\% & 51.51 & 48.10 & $-3.41$ & 20\% \\
2.20 & 5\% & 8\% & 37.24 & 35.81 & $-1.43$ & 34\% \\
2.80 & 0\% & 0\% & 51.51 & 45.66 & $-5.85$ & 7\% \\
2.80 & 0\% & 8\% & 37.24 & 33.83 & $-3.42$ & 14\% \\
2.80 & 5\% & 0\% & 51.51 & 44.19 & $-7.32$ & 3\% \\
2.80 & 5\% & 8\% & 37.24 & 32.82 & $-4.42$ & 8\% \\
\bottomrule
\end{tabular}
\end{table}

\begin{table}[!ht]\centering\small
\caption{New deterministic mean-input robustness. The default uses the saved v2 component means and full realisation. Every row retains the same six-year, 8\% real convention and is \emph{not} a new simulation.}\label{tab:robust}
\begin{tabularx}{\textwidth}{@{}Yrr@{}}
\toprule Change from default & Annual gross value (\$M) & $\Delta_d$ (\$M) \\
\midrule
None; default full realisation & 13.346 & $+2.046$ \\
Capacity and internal duplicate values at 50\% & 8.994 & $-0.074$ \\
Same with 25\% overlap deducted from remaining internal duplicate value & 8.849 & $-0.145$ \\
Shared in-house layer: 25\% fixed, 55\% of remaining build work & 13.346 & $+0.644$ \\
Same shared layer, internal rollout 2.5 years & 13.346 & $-2.788$ \\
Platform gap: residual $+\$0.5$M, rollout 1.75 years, delivered value 85\% & 13.346 & $-4.809$ \\
Platform delivered value 105\% of bespoke & 13.346 & $+9.246$ \\
Bespoke value 105\%, platform 95\% of original gross & 13.346 & $+1.696$ \\
Lognormal mean cost multiplier $e^{0.7^2/2}$ on both build inputs only & 13.346 & $+2.440$ \\
Correlation-only rank rearrangement, preserving marginal means & 13.346 & $+2.046$ \\
\bottomrule
\end{tabularx}
\end{table}

The shared-layer expression $0.25B+0.55(0.75B)=0.6625B$ is an illustrative fixed-plus-marginal architecture, not an estimated internal platform cost. The gap case adds \$0.5M to residual work outside the v2 multiplier formula; its three changes are combined intentionally and are not separate effect estimates. The two-sided cases vary option-specific value factors rather than extending the v2 triangular sampling range. The last two rows isolate \emph{mean-input} consequences of the v2 stress mechanisms: a lognormal multiplier with median one raises mean costs, while rank rearrangement preserves each marginal mean. Either mechanism can alter paired intervals and win fractions, but isolated probabilities are unavailable without a new simulation. The saved combined stress DENV mean is $+\$2.43$M, interval $-\$5.11$M to $+\$10.41$M and platform-ahead fraction 70\%; these are the original v2 results.

\section{Pilot measurement and decision-update template}\label{app:pilot}
A pilot should include a broad policy-retrieval agent, a specialist contract or procurement workflow, and a permission-sensitive incident agent. For each, build a matched in-house prototype and configured platform agent against the same frozen tasks, source snapshot, access identities and success rubric. Randomise option order for assessors where feasible. Preserve failures, abstentions and access-denied cases. Independent subject-matter reviewers should assess correctness, evidence and citations, ACL behaviour, action safety and task completion without being shown the cost model's desired answer. A numeric answer-quality score is not itself a percentage of economic value.

\begin{table}[!ht]\centering\small
\caption{Pilot record for each task, option, user and run. Keep timestamps and denominators with the raw record.}
\begin{tabularx}{\textwidth}{@{}p{0.28\textwidth}Y@{}}
\toprule Field & Required observation \\
\midrule
Task and access & Task ID, use case, complexity stratum, user/role, source version, allowed documents, permissions and option order. \\
Outcome rubric & Completion, correctness, evidence support, citation fidelity, ACL leakage, unsafe action and independent adjudication. \\
Time ledger & Baseline minutes; agent interaction, review, correction, rework and exception handling minutes; net saved minutes with uncertainty. \\
Adoption & Eligible users, active users, repeat use after novelty period, task frequency and non-use reasons. \\
Delivery ledger & Internal role-hours for connectors, permissions, integration, evaluation, security review, UAT, training and change management; elapsed queue time. \\
Reuse ledger & Capability identifiers, reuse counts, incremental adaptation hours, failed reuse attempts and security exceptions, foundation maintenance, readiness milestone dates and licensing tiers. \\
Operating ledger & Vendor seat and usage bills, hosting, model calls, support, maintenance, escalation terms and estimated switching work. \\
Benefit ledger & External purchase avoided with invoice/counterfactual; internal hours and overlap attribution; incidents avoided and incidents created with severity evidence. \\
\bottomrule
\end{tabularx}
\end{table}

Let $t_{j,u}^{\rm base}$ be total baseline minutes for a matched task of type $j$ (including its ordinary checking), and let each option's interaction, review, correction, rework and exception minutes be disjoint ledger categories. For each option and use case, calculate annual net recovered hours as
\begin{equation}\label{eq:pilottime}
H_{m,u}^{\rm net}=\frac{1}{60}\sum_j f_{j,m,u}^{\rm adopt}\bigl(t_{j,u}^{\rm base}-t_{j,m,u}^{\rm interaction}-t_{j,m,u}^{\rm review}-t_{j,m,u}^{\rm correction}-t_{j,m,u}^{\rm rework}-t_{j,m,u}^{\rm exception}\bigr).
\end{equation}
$f_{j,m,u}^{\rm adopt}$ counts actual annual tasks attempted with option $m$, including failures and abstentions. For projection from a pilot, derive it once as eligible users times sustained adoption fraction times eligible type-$j$ tasks per user-year; do not multiply an already observed adopted frequency by adoption again. Negative task-level savings remain in the sum. Cap positive saved time by each user's available annual hours in the affected work and separate cash-releasing hours from useful capacity hours. Map direct duplicate purchases to external invoices, internal duplicate work to a non-overlapping time ledger, and incident reductions to an incremental baseline net of new errors. Then calculate Eq.~\eqref{eq:generalvalue} by use case and sum the option-specific annual values to obtain a platform-to-bespoke value ratio; do not average quality percentages. Bootstrap or otherwise interval-estimate observed task and cost quantities, preserving paired tasks and clusters. Update rollout windows with shared infrastructure and security-queue work that a small pilot cannot directly observe. Recompute the paired DENV distribution and a separate cash-flow NPV where appropriate. Record the threshold convention next to every decision contour, and keep non-monetised security, residency, lock-in and workforce-capability criteria visible alongside it.

\section{Rescaled portfolio inputs}\label{app:portfolio}
Table~\ref{tab:portfolio} lists the per-agent inputs of the portfolio experiment of Section~\ref{sec:calibration}. The build, residual and value columns rescale the simulated medians of Table~\ref{tab:perusecase} proportionally so that their sums approach the portfolio means of Appendix~\ref{app:results}. The scaling factors are the ratios of the portfolio means (\$2.776M, \$1.591M and \$13.346M) to the sums of the displayed medians (\$2.737M, \$1.532M and \$13.204M), namely $1.01425$, $1.03851$ and $1.01075$. For UC-01, for example, $282\times1.01425\approx286$, $137\times1.03851\approx142$ and $1{,}200\times1.01075\approx1{,}213$ (\$K). The displayed rows sum to \$2.776M, \$1.591M and \$13.345M; the last differs by \$0.001M from the unrounded anchor of \$13.346M, which is consistent with rounding of twelve displayed values and is not a computational discrepancy. The mean of the twelve fit scores is $10.91/12\approx0.909$.

\begin{table}[!ht]
\centering\small
\caption{Rescaled inputs and assumed fit scores for the portfolio experiment (\$M). Fit scores $\phi_u$ are scenario parameters, not vendor assessments. Displayed rows sum to 2.776, 1.591 and 13.345; the unrounded value anchor is 13.346.}
\label{tab:portfolio}
\begin{tabular}{@{}lrrrr@{}}
\toprule Use case & Build $\bar B_u$ & Residual $\bar B_{{\rm res},u}$ & Value $\bar V_u$ & Fit $\phi_u$ \\
\midrule
UC-01 & 0.286 & 0.142 & 1.213 & 0.88 \\
UC-02 & 0.197 & 0.108 & 0.890 & 0.95 \\
UC-03 & 0.277 & 0.159 & 1.411 & 0.96 \\
UC-04 & 0.234 & 0.131 & 0.925 & 0.95 \\
UC-05 & 0.242 & 0.144 & 0.968 & 0.85 \\
UC-06 & 0.176 & 0.092 & 1.040 & 0.88 \\
UC-07 & 0.257 & 0.154 & 0.840 & 0.82 \\
UC-08 & 0.184 & 0.103 & 0.567 & 0.80 \\
UC-09 & 0.277 & 0.182 & 1.690 & 1.00 \\
UC-10 & 0.183 & 0.103 & 0.588 & 0.97 \\
UC-11 & 0.230 & 0.129 & 1.572 & 0.86 \\
UC-12 & 0.233 & 0.144 & 1.641 & 0.99 \\
\midrule
Sum (mean for fit) & 2.776 & 1.591 & 13.345 & 0.909 \\
\bottomrule
\end{tabular}
\end{table}

\section{General capability-level formulation}\label{app:general}
This appendix states the general problem that the evaluated whole-agent model of Section~\ref{sec:assignment} specialises. It is a research agenda; it is not solved or evaluated in this paper.

Let $k\in\mathcal K$ index reusable capabilities, $\chi_{u,m}\in\{0,1\}$ select sourcing mode $m$ for agent $u$, and $\eta_k\in\{0,1\}$ establish capability $k$. With agent value $\mathcal V_{u,m,t}$, agent lifecycle cost $\mathcal C_{u,m,t}(\eta)$ conditional on the established capabilities, capability outlay $\Phi_{k,t}$ and shared license schedule $\mathcal L_t(\chi,\eta)$, the expected discounted economic net value is
\begin{equation}\label{eq:general}
\mathbb E\Biggl[\sum_t\frac{\sum_{u,m}\chi_{u,m}\bigl(\mathcal V_{u,m,t}-\mathcal C_{u,m,t}(\eta)\bigr)-\sum_k\eta_k\Phi_{k,t}-\mathcal L_t(\chi,\eta)}{(1+d)^{t+1}}\Biggr].
\end{equation}
Shared costs must be counted once, and a full specification needs security and feasibility constraints, delivery capacity, licensing commitments, uncertainty, capability dependencies, sequencing, time-indexed investment decisions and correlated risks. Eq.~\eqref{eq:general} has no state transitions or recurrence and is not a dynamic programme; it is an objective whose specification remains open.

\bibliographystyle{plainnat-lastfirst}
\bibliography{references_v4}
\end{document}